\documentclass{article}
\usepackage[T1]{fontenc}
\usepackage[utf8]{inputenc}
\usepackage{microtype}
\usepackage{graphicx}
\usepackage{booktabs}
\usepackage{upquote}%
\usepackage{hyperref}
\usepackage[preprint]{icml2026}
\makeatletter
\newcommand{\printNoticeOnly}{\global\icml@noticeprintedtrue
  {\let\thefootnote\relax\footnotetext{\hspace*{-\footnotesep}\Notice@String}}}
\makeatother
\usepackage{amsmath,amssymb}
\graphicspath{{figures/}}
\usepackage{stfloats}
\fnbelowfloat
\makeatletter
\newcommand{\pagebottomfigure}[1]{%
  \@next\@currbox\@freelist{}{\@latex@error{No room for Figure 1}\@ehb}%
  \global\setbox\@currbox\vbox{\hsize\textwidth\@parboxrestore\col@number\@ne #1}%
  \global\count\@currbox 6%
  \@tempdima -\ht\@currbox \advance\@tempdima -\dbltextfloatsep
  \global\advance\@colht\@tempdima
  \global\vsize\@colht
  \@cons\@dblbotlist\@currbox}
\makeatother
\newcommand{\med}{\operatorname{median}}
\icmltitlerunning{Seeing the arrow of time in natural language}
\newif\ifarxivlayout
\arxivlayoutfalse
\newcommand{\paperabstract}{Natural language has an arrow of time at every scale, from the ordering of words to the causal progression of ideas. How large language models (LLMs) acquire this directionality during training remains poorly understood. Here we introduce semantic irreversibility, a measure of how strongly a language model favors a text in its original order over one whose intact chunks are arranged in reverse. We find that semantic irreversibility exhibits universal power-law scaling across corpora, decreasing as the size of the preserved chunks increases. During pre-training, language models progressively acquire coherence over larger text spans, suggesting a learning trajectory from local syntax to global discourse structure. During post-training, semantic irreversibility increases with reasoning capability and aligns more closely with task performance than next-token prediction loss does. Together, these findings establish semantic irreversibility as a scale-resolved probe of LLM learning that links the acquisition of linguistic order to the development of reasoning capabilities.}

\newcommand{\figonecaption}{\textbf{The arrow of time in language, across scales and over training.}
Semantic irreversibility measures how much more surprising a language model finds a text when its intact text chunks are placed in reverse order.
(a)~Irreversibility decreases with chunk size like a power-law (dashed fit).
(b)~During pre-training, the order of small chunks is learned before the larger ones; triangles mark each chunk size's acquisition time, the step at which it acquires half its final irreversibility.
(c)~During post-training, irreversibility rises together with reasoning accuracy.
Panels (a,b): narrative texts scored by Pythia-1.4B; (c): MuSR scored by OLMo-3-32B.}
\begin{document}
\twocolumn[
\icmltitle{Semantic irreversibility: how language models learn the arrow of time \\
from syntax to reasoning}
\ifcsname icml@noticeprintedtrue\endcsname\addtofullauthorlist{Junang Li}\addtofullauthorlist{Weishun Zhong}\fi%
\begin{center}
\begin{tabular}{c@{\hspace{3em}}c}
{\bf Junang Li} & {\bf Weishun Zhong} \\
Princeton University & Institute for Advanced Study \\
Princeton, NJ, USA & Princeton, NJ, USA \\
\texttt{junang0813@gmail.com} & \texttt{weishunzhong.ai@gmail.com}
\end{tabular}
\end{center}
\icmlkeywords{Language models, pre-training dynamics, semantic hierarchy, irreversibility}
\vskip 0.3in
\ifarxivlayout
\begin{abstract}
\paperabstract
\end{abstract}
\vskip -0.05in
\noindent{\includegraphics[width=\textwidth]{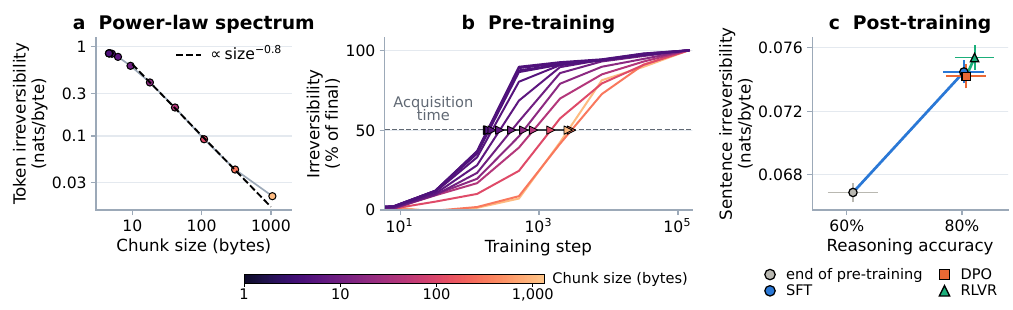}}\par
\vskip 0.04in
\captionof{figure}{\figonecaption}
\label{fig:abstract}
\else
\fi
]
\ifarxivlayout\else
\ifcsname icml@noticeprintedtrue\endcsname
\pagebottomfigure{\noindent\includegraphics[width=\textwidth]{fig0_graphical_abstract.pdf}\par
\vskip 0.04in
\captionof{figure}{\figonecaption}
\label{fig:abstract}}
\else
\begin{figure*}[t]
\centering
\includegraphics[width=\textwidth]{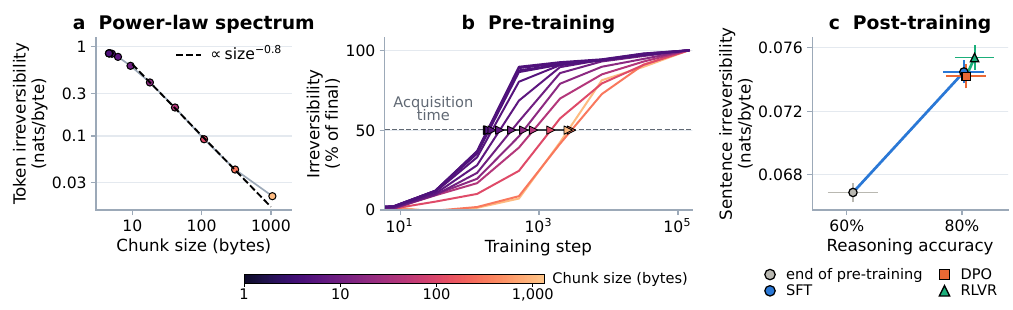}
\caption{\figonecaption}
\label{fig:abstract}
\end{figure*}
\fi
\fi
\ifcsname icml@noticeprintedtrue\endcsname\printNoticeOnly\fi
\ifarxivlayout
\clearpage
\else
\begin{abstract}
\paperabstract
\end{abstract}
\fi

\section{Introduction}

Language is ordered at multiple scales. Grammar constrains the order of words within a sentence, arguments often build from premises to conclusions, and narratives connect causes and consequences across sentences and paragraphs. Reversing the sentences of an argument, for example, preserves the grammar of each sentence but can make the reasoning difficult to follow. This asymmetry between a text's original and reversed order gives language an \textit{arrow of time}. How can we quantify this directionality, and how does its strength vary from the scale of individual words to that of entire passages?

One way to quantify this directionality is to compare the log likelihoods that a language model assigns to a text and its reversal. Reversing the entire token sequence disrupts ordering at every scale, so the log-likelihood difference combines the effects of disrupting local syntax and larger structures. \citet{sagawa2026stochastic} probed a coarser scale by reversing the order of sentences while keeping each sentence intact. These two perturbations provide reference points for measuring directionality in texts. What remains unclear is how to systematically perturb text order across scales, from individual tokens to entire passages, and quantify the likelihood cost at each scale.

The directionality of language also raises a question about learning. \citet{papadopoulos2024arrows} found that language models trained on text in forward and reverse order differ in predictive performance. For large language models (LLMs) trained on text in its original order, it remains unclear when sensitivity to ordering develops and how its evolution across stages of training depends on the scale of the text units considered. Tracing this sensitivity from pre-training through post-training may reveal how LLMs acquire linguistic structure as well as reasoning capabilities.

Here we use semantic trees obtained by recursive chunking \citep{zhong2026semantic} to organize each text into nested, semantically coherent chunks. At each scale, we reverse the order of the chunks while leaving their contents intact. We define \textit{semantic irreversibility} as the log likelihood of the original text minus that of its chunk-reversed counterpart under the same model. Semantic trees let us systematically vary chunk size while preserving each chunk’s internal linguistic coherence. Measuring the cost of reversing chunk order at each scale yields a spectrum of semantic irreversibility. Measuring this spectrum on the same texts at successive LLM training checkpoints lets us track how sensitivity to ordering develops at each scale.

Figure~\ref{fig:abstract} summarizes the main findings, using narrative prose as an example corpus for the analyses. Semantic irreversibility decreases approximately as a power-law with chunk size and remains measurable at the largest scales examined (Fig.~\ref{fig:abstract}a). During pre-training, semantic irreversibility rises earlier at smaller chunk sizes. The training time required to reach half of the final semantic irreversibility increases almost monotonically with chunk size (triangle markers in Fig.~\ref{fig:abstract}b), indicating that language models learn local syntax first and global discourse structure later. During different stages of post-training, semantic irreversibility measured on example reasoning traces rises alongside task accuracy (Fig.~\ref{fig:abstract}c).

Sections~\ref{sec:spectra}--\ref{sec:posttraining} extend these analyses across corpora, models, and benchmarks. At the token scale, semantic irreversibility is similar across genres. When sentences are kept intact, differences across genres widen, with higher irreversibility in texts with more apparent causal structure. The pre-training analyses trace when sensitivity to longer-range ordering develops, and the post-training analyses show that semantic irreversibility tracks reasoning performance more closely than next-token prediction loss. Together, these results suggest that language models learn the arrow of time progressively, from local word order to longer-range discourse organization, and that greater sensitivity to the ordering in example reasoning traces accompanies gains in reasoning performance.

\begin{figure*}[t]
\centering
\includegraphics[width=\textwidth]{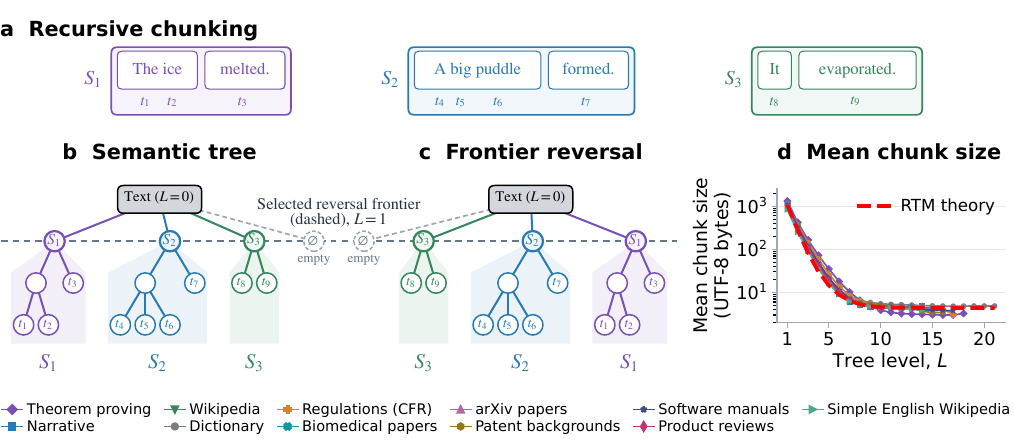}
\caption{\textbf{Semantic trees, frontier reversal, and chunk sizes.} (a) Three illustrative sentences are split into finer chunks; tokens $t_1,\ldots,t_9$ are marked below the words. (b) Their semantic tree contains unequal sentence subtrees; the dashed line selects the $L=1$ frontier, including an empty fourth slot permitted by $K=4$. (c) Reversal changes $S_1,S_2,S_3$ to $S_3,S_2,S_1$ while preserving internal token order. Colors in (a--c) identify chunks. (d) Pooled mean frontier-chunk bytes of the 1,146 texts (92--110 per corpus) on a logarithmic axis; colors and markers identify corpora as in the legend. The red dashed $K=4$ random-tree prediction uses the mean text length ($N=974$ tokens, or 4,243 bytes), with no fitted parameters. The individual text-length distributions for all corpora are shown in Fig.~\ref{fig:lengths}.}
\label{fig:schematic}
\end{figure*}

\section{Related Work}
\paragraph{Arrows of time in language.}

Studies of forward and backward language modeling have found differences in how well models predict text in the two directions \citep{papadopoulos2024arrows,yu2025reverse}. Earlier work found that an LSTM is more sensitive to word order in nearby context than in distant context \citep{khandelwal2018sharp}. In Transformers, \citet{chang2024characterizing} found that models generate longer, more coherent passages as pre-training progresses. We probe this development by measuring the log probabilities that successive checkpoints assign to the same texts under controlled changes in order. \citet{sagawa2026stochastic} evaluated GPT-2 after pre-training and found that reversing the order of intact sentences reveals differences between causally ordered texts and collections of independent statements that token reversal obscures. We build on these observations by using semantic chunking to reverse the order of coherent chunks at multiple scales while preserving each chunk’s internal structure. We then trace how order sensitivity develops at each scale through pre-training and post-training.

\paragraph{Semantic hierarchy and model development.}
\citet{zhong2025random} introduced the random tree model to describe how human memory organizes narratives into a hierarchy of semantic chunks. \citet{zhong2026semantic} and \citet{Sivan2026information} showed that the model captures empirical chunk-size distributions and predicts entropy rates consistent with language-model estimates across corpora. Hierarchical representations also arise in text segmentation and retrieval. Earlier work uses lexical cohesion to identify topics and their subtopics \citep{eisenstein2009hierarchical}, while more recent LLM-based retrieval-augmented generation methods recursively cluster and summarize passages to support retrieval at different levels of abstraction \citep{sarthi2024raptor}. In our study, each level of a semantic tree specifies which chunks of the original text to keep intact when reversing their order. By scoring each text and its chunk-reversed versions at successive checkpoints of Pythia \citep{biderman2023pythia} and OLMo \citep{olmo2025}, we track when sensitivity to ordering develops at each scale.

\paragraph{Irreversibility in other fields.}
In nonequilibrium statistical physics, irreversibility is quantified by comparing the probabilities of forward and time-reversed trajectories, an approach closely linked to entropy production \citep{roldan2010estimating}. Related measures have been used to study the arrow of time in living systems, from biochemical dynamics to collective neural activity, and to examine how it depends on the scale of observation \citep{li2024measuring,lynn2022decomposing,tan2021scale}.

\section{Semantic-Tree Irreversibility}
\label{sec:method}

To probe directionality at different scales, we first identify the units over which a text is semantically coherent. Sections, paragraphs, and sentences provide familiar units, but their boundaries capture only some of the scales at which a text is organized. We instead use semantic chunking to partition a text into contiguous, semantically coherent chunks \citep{zhong2026semantic}. We then apply the same procedure recursively to each chunk until it reaches the desired granularity, such as a sentence or a token (Appendix~\ref{app:chunking}). The resulting semantic tree has the full text at its root (level $L=0$), intermediate chunks at its internal nodes, and the smallest retained chunks at its leaves. Since each chunk is determined by semantics, its size can vary within a level, and leaves can occur at different depths. 

Figure~\ref{fig:schematic}b shows the semantic tree for the text in panel (a). The three sentences form the three nonempty children of the root at level $L=1$. Each sentence is then divided into finer chunks, ending in individual words in this illustration. To obtain a partition of the full text at level $L$, we take all nonempty chunks at that depth together with any leaves at shallower depths. We call this set of chunks the \emph{frontier} at level $L$. Because each split partitions its parent chunk, concatenating the frontier chunks in their original order reconstructs the full text. For example, the level-3 frontier in Fig.~\ref{fig:schematic}b consists of the individual tokens $t_1,\ldots,t_9$. The tokens $t_1,t_2,t_4,t_5,t_6$ lie at level 3, while the leaves $t_3,t_7,t_8,t_9$ terminate at level 2 and are carried forward into the frontier. Including these shallower leaves ensures that the frontier covers the entire text.

The semantic tree lets us perturb text order at a chosen depth while preserving the order within each frontier chunk. Let $(C_1,\ldots,C_M)$ be the nonempty chunks on the frontier at level $L$, listed in their original order, so that $X = C_1 \cdots C_M$. We define the frontier reversal map $R_L$ by
\begin{equation}
    R_L(X) := C_M \cdots C_1.
    \label{eq:reversal}
\end{equation}
The map reverses the order of the chunks and preserves the token order within each chunk. At the root, the frontier consists of the full text, so $R_0$ is the identity. At the deepest frontier, every chunk is a leaf. When the leaves are individual tokens, this gives full token reversal. In Fig.~\ref{fig:schematic}c, reversing the $L=1$ frontier changes the sentence order from $S_1,S_2,S_3$ to $S_3,S_2,S_1$ while preserving the word order within each sentence. Appendix~\ref{app:example} works through a larger tree from the data.

\begin{figure*}[t]
\centering
\includegraphics[width=\textwidth]{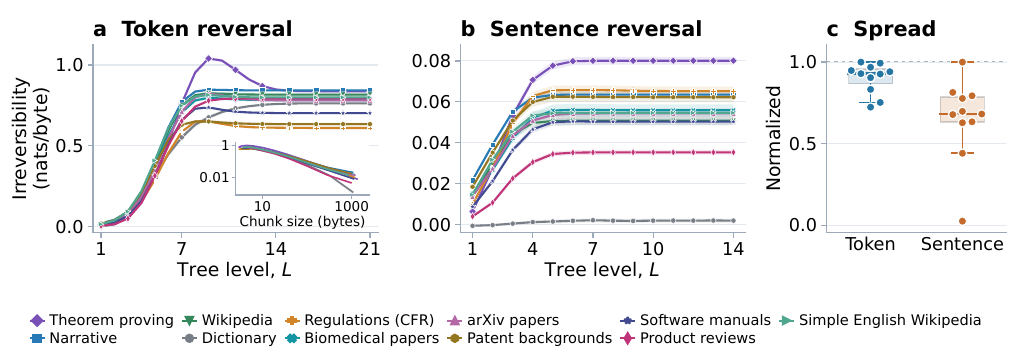}
\caption{\textbf{Irreversibility spectra for token and sentence ordering across eleven corpora.}
(a) Mean cumulative irreversibility under reversal of trees with token leaves, against tree level $L$. Inset: the same spectra against the pooled mean frontier-chunk size at each level; both axes are logarithmic. (b) Mean cumulative irreversibility under reversal of trees with sentence leaves, against tree level. Shading indicates $\pm 1$ SEM; note that panels (a), (b) have different vertical scales.
(c) Corpus means at the deepest frontier, normalized separately for each reversal type by the largest corpus mean. Points represent individual corpora. Boxes span the interquartile range, lines mark medians, and whiskers extend to the most extreme points within $1.5$ times the interquartile range of the box. }
\label{fig:spectra}
\end{figure*}

Following \citet{zhong2026semantic}, we allow at most $K=4$ children per split. Bounding each split to at most $K$ children allows us to use a random-tree model to relate frontier depth to chunk size \citep{zhong2026semantic}. For a document of $N$ tokens, the model predicts a mean frontier chunk size at level $L$ of
\begin{equation}
    \mu_L(N)=
    \frac{N}{\displaystyle\sum_{j=1}^{N}(-1)^{j+1}\binom Nj
    \left[\frac{K}{\binom{j+K-1}{K-1}}\right]^L}.
    \label{eq:rtm}
\end{equation}
Appendix~\ref{app:rtm} derives this result.

We apply recursive semantic chunking to 1,146 texts drawn from eleven corpora spanning mathematical, narrative, expository, technical, and item-based writing, with roughly 100 texts per corpus. Although document lengths vary across the collection (Appendix~\ref{app:data}), the pooled mean frontier chunk sizes follow the random-tree prediction over nearly the full depth range (Fig.~\ref{fig:schematic}d). We evaluate Eq.~\eqref{eq:rtm} at the rounded mean root length of $N=974$ chunker tokens, corresponding to about 4,243 bytes. With no fitted parameters, the prediction captures the decrease in mean chunk size from roughly $10^3$ bytes to the single-token limit, consistent with the self-similar structure of recursive chunking. This relation lets us choose a reversal depth for a target mean chunk size by selecting the integer $L$ whose predicted $\mu_L(N)$ is closest to the target.

\section{The Irreversibility Spectrum}
\label{sec:spectra}

To quantify the cost of disrupting text order at level $L$, we compare the likelihoods that the same language model $\theta$ assigns to the original text $y$ and its frontier reversal $R_Ly$. We define \emph{semantic irreversibility} at level $L$ as
\begin{equation}
    \sigma_{\theta,L}(y)=\frac{1}{B(y)}
    \log\frac{P_\theta(y)}{P_\theta(R_Ly)},
    \label{eq:sigma}
\end{equation}
where $B(y)$ is the length of $y$ in UTF-8 bytes. This normalization expresses irreversibility in nats per byte, allowing comparisons across models whose tokenizers assign different token counts to the same text \citep{gao2020pile}. Positive values indicate that the model favors the original order, and negative values indicate that it favors the reversed order. The dependence of $\sigma_{\theta,L}(y)$ on $L$ defines the \emph{irreversibility spectrum}.

We measure this spectrum using the final pre-training checkpoint of Pythia-1.4B. For each text, we construct two semantic trees, one with tokens as leaves and one with sentences as leaves. In both trees, $\sigma_{\theta,0}(y)=0$ because reversal at the root leaves the text unchanged. At $L=1$, the score measures the cost of reversing the order of the root's immediate children. At the deepest frontier ($L=L_{\max}$), the token tree gives a full token-sequence reversal, while the sentence tree reverses the order of sentences and preserves their internal wording. Figure~\ref{fig:spectra}a,b shows the token-tree and sentence-tree spectra, respectively, averaged over roughly 100 texts per corpus. Because token-tree depth varies across corpora, the inset of Fig.~\ref{fig:spectra}a also shows the token-tree spectra against the pooled mean chunk size at each level, allowing comparison at similar chunk sizes across corpora (see Fig.~\ref{fig:schematic}d). 

\begin{figure*}[t]
\centering
\includegraphics[width=\textwidth]{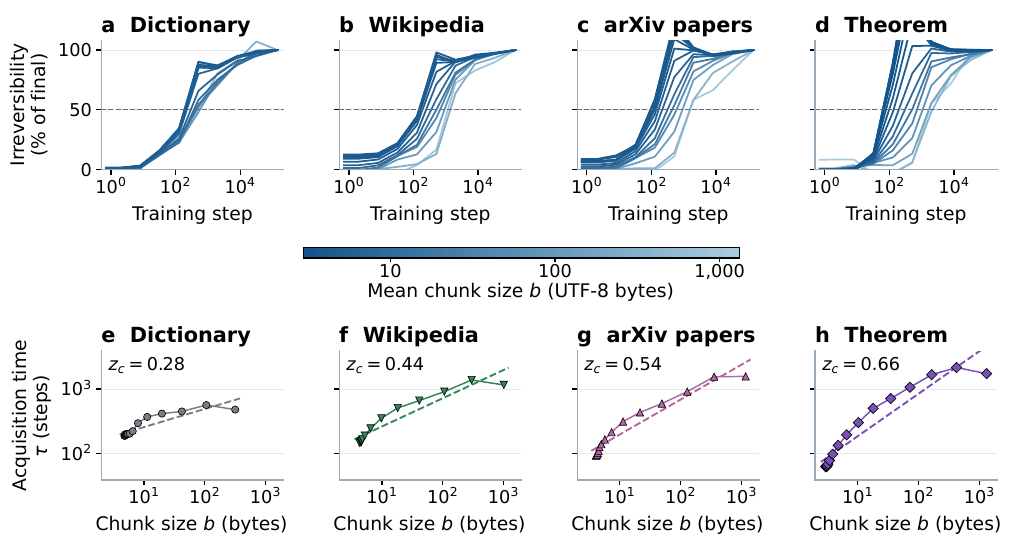}
\caption{\textbf{Acquisition of token order during pre-training.} (a--d) Final-value-normalized irreversibility at ten Pythia-1.4B checkpoints for dictionary, Wikipedia, arXiv papers, and theorem proving, one curve per tree level $L$, shaded by the mean chunk size $b$ of the corresponding level. The dashed line marks 50\%; the finest levels of arXiv papers and theorem proving overshoot (to 125\% and 187\%) and leave the displayed range. (e--h) Acquisition time $\tau$, the training step at which a level first reaches half of its final irreversibility, against $b$ for the same corpora; one point per level. Dashed lines are least-squares fits of $\tau=a_cb^{z_c}$.}
\label{fig:learning}
\end{figure*}

Using reversals on the token trees, we find that semantic irreversibility exhibits universal scaling with the chunk size across different corpora (Fig.~\ref{fig:spectra}a, inset), similar to the power-law spectrum shown in Fig.~\ref{fig:abstract}a, with fitted exponents ranging from $-0.78$ to $-1.06$ (Appendix~\ref{app:allcorpora}). In contrast, the spectra for sentence trees vary widely across corpora (Fig.~\ref{fig:spectra}b). The dictionary corpus has a nearly flat spectrum, consistent with weak dependence on the ordering of its entries. The theorem-proving corpus shows much greater sensitivity to reversal, consistent with proofs in which later steps build on earlier arguments. 

To compare the relative spread across corpora, we normalize each corpus's endpoint irreversibility by the largest endpoint for the same tree type (Fig.~\ref{fig:spectra}c). The narrative corpus sets the maximum for token trees and the theorem-proving corpus for sentence trees. The across-corpus standard deviation is roughly three times as large for sentence trees as for token trees. The narrower spread for token trees is consistent with a broadly shared penalty for disrupting word formation, syntax, and other short-range dependencies. This local penalty can obscure differences across corpora in their sensitivity to the ordering of intact sentences and larger chunks. By decomposing the sentence-tree spectra into level-by-level increments, Appendix~\ref{app:increments} identifies three patterns of sentence-level organization: weak sensitivity to sentence order, sensitivity distributed across scales, and a preferred coherence scale of about four sentences.

\section{Acquisition of the Semantic Hierarchy}
\label{sec:pretraining}

\subsection{Fine Scales Are Learned Before Coarse Scales}
\label{sec:fine-scale}
In Section~\ref{sec:spectra}, we compared irreversibility across texts using the pre-training endpoint of Pythia-1.4B. We now ask how the model acquires this sensitivity to order. To answer this, we hold the trees and reversal texts fixed and rescore them at ten Pythia-1.4B checkpoints, from initialization through the pre-training endpoint (training step 143,000, Appendix~\ref{app:estimators}).

\begin{figure*}[t]
\centering
\includegraphics[width=\textwidth]{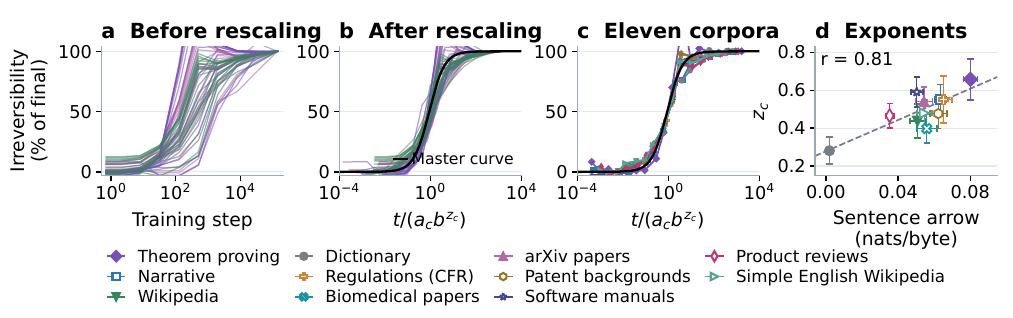}
\caption{\textbf{Dynamical collapse and its exponents.} (a) All the acquisition curves in Fig.~\ref{fig:learning}a--d. Colors identify corpora. (b) The same curves against $t/(a_cb^{z_c})$, using the fitted power-laws from Fig.~\ref{fig:learning}e--h without additional parameters. (c) All eleven corpora (155 acquisition curves in total), averaged within 0.4-decade bins of rescaled time for display. Black curves in (b,c) are a reference logistic function. (d) Exponent $z_c$ against deepest sentence-tree irreversibility. Vertical bars are $\pm1.96$ standard errors of the fitted slope; horizontal bars are 95\% text-bootstrap intervals. The dashed line is an unweighted regression.}
\label{fig:rescaling}
\end{figure*}

For each corpus $c$ and tree level $L$, we take the median irreversibility over texts at each checkpoint and divide it by its value at the final checkpoint.
Figure~\ref{fig:learning}a--d shows these acquisition curves for dictionary, Wikipedia, arXiv papers, and theorem proving.
We summarize each curve by its acquisition time $\tau$, the training step at which it first reaches 50\% of its final value, interpolated in log training step (for all corpora, see Appendix~\ref{app:allcorpora}).
To relate acquisition time $\tau$ to the semantic scale at which it is measured, we use the mean chunk size $b_{c,L}$ of each level as in Fig.~\ref{fig:schematic}d (Appendix~\ref{app:estimators}).

Across corpora, the model develops sensitivity to the order of small chunks earlier than to the order of large chunks. Early in training, reversals of small chunks already incur a substantial penalty, while sensitivity to the order of larger chunks remains well below its final value. The ratio of the latest to the earliest acquisition time rises from 3.0 for dictionary to 9.3 for Wikipedia, 16.9 for arXiv papers, and 34.4 for theorem proving. The narrow range of acquisition times for dictionary is consistent with the weak dependence on sentence order in that corpus (Section~\ref{sec:spectra}).

At the finest scales, sensitivity can overshoot its final value during training. For chunks of 3--5 bytes, roughly the size of a single token, irreversibility peaks at step 512, reaching up to 187\% of its final value for theorem proving and 125\% for arXiv papers before declining. For theorem proving, the spectrum at the final pre-training checkpoint also has a peak across scales: irreversibility is highest for chunks of about 5 bytes and decreases for smaller chunks (Fig.~\ref{fig:spectra}a). Both corpora contain mathematical notation. One possible explanation is that the model initially penalizes changes in symbol order broadly and later learns that some exchanges, such as swapping the operands of a commutative operation, preserve the plausibility of an expression.

\subsection{Acquisition Time Grows as a Power of Chunk Size}
How much later is larger-scale order learned?
For chunk sizes $b_{c,L}\gtrsim 10$ bytes, acquisition time increases approximately linearly with chunk size on logarithmic axes (Fig.~\ref{fig:learning}e--h). To quantify how much later the model learns larger-scale order, we fit a power-law for each corpus $c$,
\begin{equation}
\tau(c,L)\simeq a_c\,b_{c,L}^{\,z_c}
\label{eq:powerlaw}
\end{equation}
using least squares in $\log\tau$ over its levels $L$.
Across the eleven corpora, these fits explain 81--95\% of the within-corpus variance in $\log\tau$. The prefactor $a_c$ sets the overall time scale, while the exponent $z_c$ determines the relative delay between fine and coarse scales. Doubling the chunk size multiplies the acquisition time by $2^{z_c}$. For Wikipedia, $z_c \approx 0.44$, so a doubling corresponds to an increase of about 35\% in acquisition time.

The scaling law is only approximate, and departures from the power-law are most apparent at the ends of the observed range. For example, in Wikipedia, the curve flattens at large chunk sizes, with the coarsest level reaching its acquisition threshold no later than the next finer level (Fig.~\ref{fig:learning}f); in theorem proving, acquisition time rises more steeply than the fit at small chunk sizes (Fig.~\ref{fig:learning}h).

\begin{figure*}[t]
\centering
\includegraphics[width=\textwidth]{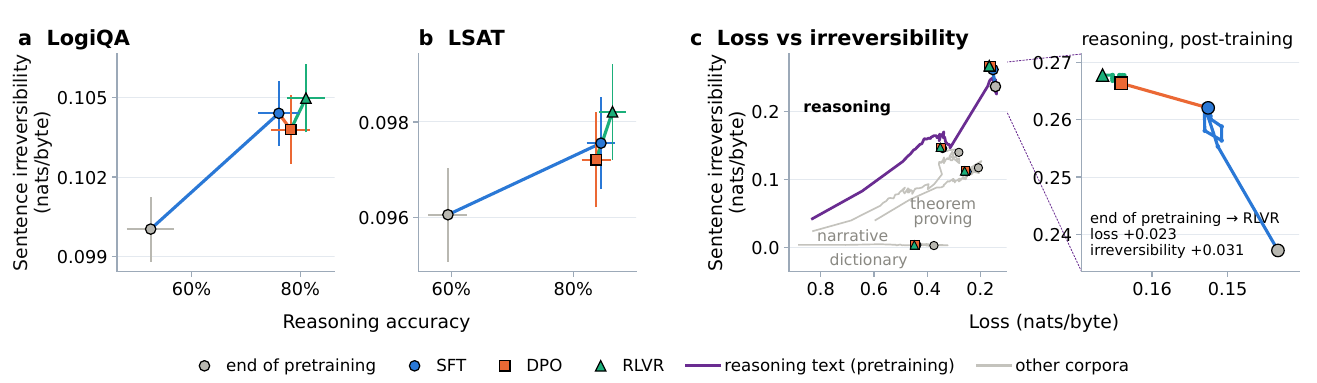}
\caption{\textbf{Post-training raises irreversibility together with reasoning accuracy.}
(a,b)~Sentence-level irreversibility of fixed context--question--explanation texts against reasoning accuracy, for the end of pre-training and the released SFT, DPO and RLVR checkpoints of OLMo-3-32B, on LogiQA (a) and LSAT (b); MuSR is shown in Fig.~\ref{fig:abstract}c.
Each line segment is colored by the stage it leads to.
Vertical bars are text-level SEMs; horizontal bars are normal-approximation 95\% binomial intervals.
(c)~Irreversibility against loss on the same text, both in nats/byte (mean over 30 texts per corpus), for 94 checkpoints of the same chain on four corpora; the loss axis is inverted so that pre-training runs left to right.
Reasoning text is highlighted (purple during pre-training) and the other corpora are grey; markers give the four stage endpoints.
Right panel of (c): a zoomed-in view of the reasoning text curve from the end of pre-training to the end of RLVR from the left panel.}
\label{fig:posttraining}
\end{figure*}

\subsection{Dynamical Collapse}

Equation~\eqref{eq:powerlaw} describes when each level reaches 50\% of its final irreversibility. To test whether the same time scale also captures the shape of the learning curve, we divide the training step $t$ by the fitted acquisition time $a_c b_{c,L}^{z_c}$. If chunk size primarily sets the time scale of learning, plotting progress against $t/(a_c b_{c,L}^{z_c})$ should align the curves over much of their rise.

Before rescaling, the 50\% crossing times for the four corpora in Fig.~\ref{fig:learning}a--d span roughly one and a half decades of training steps (Fig.~\ref{fig:rescaling}a). After rescaling, the curves approximately collapse onto a common sigmoid (Fig.~\ref{fig:rescaling}b). The same pattern holds across all eleven corpora, comprising 155 levels and 1,395 checkpoint observations (Fig.~\ref{fig:rescaling}c). Rescaling reduces the spread of the 50\% crossing times from 0.42 to 0.12 decades. For reference, we show a logistic curve in log rescaled time with a steepness of 2.99 per decade (Fig.~\ref{fig:rescaling}b,c). The main departures from this curve are overshoots in the theorem-proving and arXiv corpora and positive initial values at some levels in Wikipedia and arXiv, which remain after normalization by the final value. Appendix~\ref{app:collapse} obtains nearly the same exponents by subtracting the initial baseline and fitting the collapse to progress during the first rise.

\subsection{Relation to Sentence-Order Sensitivity}
\label{sec:sentence-relation}

The exponent $z_c$ measures how strongly acquisition time depends on chunk size within a corpus. What accounts for its variation across corpora? For the four corpora in Fig.~\ref{fig:learning}, the exponents follow the same rank order as their sentence-level irreversibilities (0.002, 0.051, 0.054, and 0.080 nats per byte, respectively). In fact, we find that across all eleven corpora, $z_c$ correlates strongly with irreversibility under sentence-order reversal (Fig.~\ref{fig:rescaling}d; Pearson $r=0.81$, $p=0.002$). Corpora with stronger sentence-level irreversibility also show a greater relative delay between learning fine-scale and coarse-scale order. This suggests that when coherence depends more strongly on how sentences fit together, models take proportionally longer to learn that larger-scale directionality.

\section{Irreversibility of Post-Training}
\label{sec:posttraining}
In pre-training, loss and irreversibility are confounded. 
As the model gets better at predicting text (falling loss), it also learns the order of language (rising irreversibility; Section~\ref{sec:pretraining}). 
Post-training, however, moves the objective away from predicting text and toward producing preferred responses. 
Supervised fine-tuning (SFT) keeps the same objective but narrows the data from web text to chat-formatted examples; direct preference optimization (DPO) changes the objective to ranking a preferred response above a rejected one; and reinforcement learning with verifiable rewards (RLVR) goes furthest: the model generates its own answers and is rewarded only when the final answer is correct. 
Since nothing after pre-training rewards predicting ordinary text, loss on held-out text is expected to rise even as the model becomes a better reasoner.
Unfortunately, whether a post-trained model actually reasons better can only be judged afterwards, by running it on a benchmark and scoring its answers.
Loss offers no early indication.
Here we ask whether irreversibility, measured on a fixed text without any generation, can indicate this gain in reasoning.

We follow OLMo-3-32B~\citep{olmo2025} from the end of pre-training through SFT, DPO and RLVR, using the released checkpoint of each stage from a single verified chain (Appendix~\ref{app:posttraining}).
We use three benchmarks that pose reasoning problems in prose: MuSR \citep{sprague2024musr}, a set of long murder-mystery-style stories; LogiQA \citep{liu2020logiqa}, logic puzzles from Chinese civil-service exams; and the LSAT tasks in AGIEval \citep{zhong2023agieval}.
The question and its answer alone do not contain the reasoning that connects them, and that reasoning is what post-training aims to improve.
We therefore ask an external model, Qwen3-32B~\citep{qwen2025}, to write one worked explanation per question, and keep only explanations that reach the correct answer (501/649 LogiQA, 900/1,009 LSAT, and 483/756 MuSR questions).
For each kept question, we join the context, question and explanation into a single text.
These texts form a fixed corpus: every checkpoint is scored on the same texts, so any change in sentence-level irreversibility comes from the model rather than from the text.
Accuracy is measured separately: at each checkpoint, the model reads the same questions, writes its own reasoning, and gives an answer.

As shown in Fig.~\ref{fig:abstract}c and Fig.~\ref{fig:posttraining}a,b, irreversibility rises together with accuracy, and the stage that improves accuracy the most also raises irreversibility the most.
SFT produces by far the largest gain in accuracy, from 61.1\% to 80.3\% on MuSR, 52.5\% to 76.0\% on LogiQA, and 59.4\% to 84.6\% on LSAT. 
Irreversibility also rises more at this step than at either of the later stages.
DPO, in contrast, changes accuracy by less than three points, with mixed sign, and slightly reduces irreversibility on all three benchmarks. 
RLVR then raises both again: accuracy reaches 82.2\%, 81.0\%, and 86.4\%, and irreversibility increases by a further 1--2\%. 
Within each benchmark, the three stages therefore rank in the same order by accuracy gain and by irreversibility gain.
Irreversibility thus tracks the direction of change within a task.

Next-token prediction loss on the same texts does not show this pattern.
On all three benchmarks it rises at every post-training stage: by about 0.03 nats/byte at SFT, 0.01 at DPO, and 0.002 at RLVR.
Loss therefore grows most at SFT, exactly the step where accuracy improves most, and DPO raises it by about 40\% as much as SFT while leaving both accuracy and irreversibility essentially unchanged.
Judged by loss alone, every post-training stage would look like a step backward.

Why does irreversibility follow accuracy when loss does not?
Irreversibility compares two orderings of the same text.
A change in how familiar the text is to the model affects both orderings similarly and largely cancels, leaving the model's preference for the original order.
Fig.~\ref{fig:posttraining}c tests this on ordinary text outside any benchmark.
We score four corpora at 94 checkpoints of the same chain, from early pre-training to the end of RLVR: dictionary entries, narrative, theorem proving, and reasoning text, the chain-of-thought math solutions that DeepSeek-R1 \citep{deepseek2025r1} wrote for competition problems \citep{openr1math2025}. For each corpus we report irreversibility and loss on the same texts.
During pre-training, the two move together, as for Pythia (Section~\ref{sec:pretraining}): loss falls on all four corpora, while irreversibility rises on narrative, reasoning and theorem-proving text and stays near zero on dictionary entries, which have little order to learn.
After pre-training, loss rises on every corpus.
Irreversibility, in contrast, rises clearly only on reasoning text (Fig.~\ref{fig:posttraining}c, right), with most of it at SFT.
On narrative text it rises only slightly, on dictionary entries it is unchanged despite the largest loss increase, and on theorem proving it decreases, mostly at SFT.
The rise in loss is thus a general effect of leaving the pre-training distribution, whereas the rise in irreversibility is specific to text whose order carries an argument in prose, the kind of text that makes up the benchmark explanations.

Together, these results suggest that the sentence-level irreversibility of fixed reasoning texts can indicate a post-training gain in reasoning accuracy without generating or grading any answers, whereas loss on the same texts points the wrong way.

\section{Discussion and Limitations}
We introduced semantic irreversibility, which compares the likelihood that a language model assigns to a text with the likelihood of a version whose semantic chunks are placed in reverse order. 
Recursive semantic chunking makes the size of the preserved chunks a controlled variable and turns a single reversal score into a spectrum. 
Across eleven corpora, the cost of reversal falls approximately as a power of chunk size, and differences between kinds of text appear mainly above the sentence. 
During pre-training, the model becomes sensitive to the order of small chunks before that of large chunks, and the acquisition time grows approximately as a power of chunk size. 
During post-training, the sentence-level irreversibility of fixed reasoning texts rises with reasoning accuracy, even though next-token prediction loss gets worse.

Earlier work showed that nearby word order matters more for next-token prediction than distant word order in an LSTM \citep{khandelwal2018sharp}, and that neural networks tend to learn lower-order statistics before higher-order interactions \citep{belrose2024statistics,rende2024distributional}. How this learning progression extends to the ordering of coherent text spans, how acquisition time scales with span size, and how that scaling varies across corpora remain open questions. We address these questions by tracking semantic irreversibility across training checkpoints for coherent text spans of different sizes. We find that the progression from local to larger-scale order extends beyond the sentence level, with acquisition time growing approximately as a power of chunk size. The exponent varies across corpora and tends to be larger in those with greater sentence-level irreversibility. This suggests that the more a text's coherence depends on sentence order, the greater the relative delay between learning local and larger-scale order.

During pre-training, irreversibility rises while loss falls, whereas during post-training the two go in opposite directions.
Loss on a fixed text can be thought of as combining two effects, how familiar the text is to the model and how well the model captures its order.
As post-training moves the model away from its pre-training distribution, loss rises on every corpus and benchmark we scored.
Semantic irreversibility, on the other hand, depends on order rather than on familiarity.
A change in how familiar a text is to the model need not change how strongly the model prefers its original order.
On dictionary entries, for example, loss rises by 0.07 nats per byte while irreversibility does not change.
On prose reasoning texts, irreversibility rises together with accuracy, most strongly at SFT, without the model generating or grading any answers.
It could therefore serve as an inexpensive signal for monitoring training alongside benchmark evaluation.
Using irreversibility to guide training, from selecting checkpoints to serving as an auxiliary training objective, is a direction for future research.

At the same time, we acknowledge several limitations of our study.
First, measuring how irreversibility develops requires models whose intermediate checkpoints are public, so we study only two fully open models, Pythia-1.4B and OLMo-3-32B.
Despite their differences in size, training data and tokenizer, their semantic irreversibility during pre-training agrees qualitatively, with similar spectra and with small chunks acquired before large ones.
However, OLMo-3's earliest released checkpoint after initialization comes after 8.4 billion tokens, when most levels have already passed half of their final value, so their acquisition times and the power-law cannot be resolved (Appendix~\ref{app:olmo}).
We expect the acquisition pattern to hold more generally, but most state-of-the-art models do not release their training trajectories, and our computational resources did not allow us to go beyond about 32 billion parameters.
We hope that groups with access to training trajectories will apply semantic irreversibility to their own models.

Second, the post-training signal is specific to prose arguments.
We ran the same experiment on ZebraLogic, whose texts are lists of clues.
Irreversibility falls at SFT even though accuracy rises (Appendix~\ref{app:posttraining}).
We speculate that the clues can be listed in any order without changing the puzzle, so there is little order to measure.
Finally, our study focuses on natural language.
Code and other formal languages have their own notions of order, such as dependencies between functions, and we leave them to future work.

\section*{Acknowledgments}
W.Z. thanks Misha Tsodyks for helpful discussions and acknowledges support from NSF ACCESS Discover Grant CIS240836 and from the Simons Foundation at the Institute for Advanced Study.

\section*{Use of AI Tools}
Apart from the language models that are studied or used as experimental instruments in this work, the authors used AI assistants, Claude (Anthropic) and ChatGPT (OpenAI), to help write and debug code for the numerical experiments and data analysis. The authors wrote the first draft of the manuscript and used these tools to edit it for language and clarity. The authors reviewed and edited all AI-assisted output and take full responsibility for the content of this publication.

\bibliography{references}

\begin{thebibliography}{25}
\providecommand{\natexlab}[1]{#1}
\providecommand{\url}[1]{\texttt{#1}}
\expandafter\ifx\csname urlstyle\endcsname\relax
  \providecommand{\doi}[1]{doi: #1}\else
  \providecommand{\doi}{doi: \begingroup \urlstyle{rm}\Url}\fi

\bibitem[Belrose et~al.(2024)Belrose, Pope, Quirke, Mallen, and
  Fern]{belrose2024statistics}
Belrose, N., Pope, Q., Quirke, L., Mallen, A., and Fern, X.
\newblock Neural networks learn statistics of increasing complexity.
\newblock In \emph{Proceedings of the 41st International Conference on Machine
  Learning}, volume 235 of \emph{PMLR}, pp.\  3382--3409, 2024.

\bibitem[Biderman et~al.(2023)Biderman, Schoelkopf, Anthony, Bradley, O'Brien,
  Hallahan, Khan, Purohit, Prashanth, Raff, Skowron, Sutawika, and van~der
  Wal]{biderman2023pythia}
Biderman, S., Schoelkopf, H., Anthony, Q., Bradley, H., O'Brien, K., Hallahan,
  E., Khan, M.~A., Purohit, S., Prashanth, U.~S., Raff, E., Skowron, A.,
  Sutawika, L., and van~der Wal, O.
\newblock {Pythia}: A suite for analyzing large language models across training
  and scaling.
\newblock \emph{arXiv preprint arXiv:2304.01373}, 2023.
\newblock \doi{10.48550/arXiv.2304.01373}.
\newblock URL \url{https://arxiv.org/abs/2304.01373}.

\bibitem[Chang et~al.(2024)Chang, Tu, and Bergen]{chang2024characterizing}
Chang, T.~A., Tu, Z., and Bergen, B.~K.
\newblock Characterizing learning curves during language model pre-training:
  Learning, forgetting, and stability.
\newblock \emph{Transactions of the Association for Computational Linguistics},
  12:\penalty0 1346--1362, 2024.

\bibitem[{DeepSeek-AI}(2025)]{deepseek2025r1}
{DeepSeek-AI}.
\newblock {DeepSeek-R1}: Incentivizing reasoning capability in {LLMs} via
  reinforcement learning.
\newblock \emph{arXiv preprint arXiv:2501.12948}, 2025.
\newblock URL \url{https://arxiv.org/abs/2501.12948}.

\bibitem[Eisenstein(2009)]{eisenstein2009hierarchical}
Eisenstein, J.
\newblock Hierarchical text segmentation from multi-scale lexical cohesion.
\newblock In \emph{Proceedings of Human Language Technologies: The 2009 Annual
  Conference of the North American Chapter of the Association for Computational
  Linguistics}, pp.\  353--361, 2009.

\bibitem[Gao et~al.(2020)Gao, Biderman, Black, Golding, Hoppe, Foster, Phang,
  He, Thite, Nabeshima, Presser, and Leahy]{gao2020pile}
Gao, L., Biderman, S., Black, S., Golding, L., Hoppe, T., Foster, C., Phang,
  J., He, H., Thite, A., Nabeshima, N., Presser, S., and Leahy, C.
\newblock The {Pile}: An 800{GB} dataset of diverse text for language modeling.
\newblock \emph{arXiv preprint arXiv:2101.00027}, 2020.
\newblock \doi{10.48550/arXiv.2101.00027}.
\newblock URL \url{https://arxiv.org/abs/2101.00027}.

\bibitem[{Hugging Face}(2025)]{openr1math2025}
{Hugging Face}.
\newblock {OpenR1-Math-220k}.
\newblock \url{https://huggingface.co/datasets/open-r1/OpenR1-Math-220k}, 2025.

\bibitem[Khandelwal et~al.(2018)Khandelwal, He, Qi, and
  Jurafsky]{khandelwal2018sharp}
Khandelwal, U., He, H., Qi, P., and Jurafsky, D.
\newblock Sharp nearby, fuzzy far away: How neural language models use context.
\newblock In \emph{Proceedings of the 56th annual meeting of the Association
  for Computational Linguistics (Volume 1: Long Papers)}, pp.\  284--294, 2018.

\bibitem[Li et~al.(2024)Li, Liu, Szurek, and Fakhri]{li2024measuring}
Li, J., Liu, C.-W.~J., Szurek, M., and Fakhri, N.
\newblock Measuring irreversibility from learned representations of biological
  patterns.
\newblock \emph{PRX Life}, 2\penalty0 (3):\penalty0 033013, 2024.

\bibitem[Liu et~al.(2020)Liu, Cui, Liu, Huang, Wang, and Zhang]{liu2020logiqa}
Liu, J., Cui, L., Liu, H., Huang, D., Wang, Y., and Zhang, Y.
\newblock {LogiQA}: A challenge dataset for machine reading comprehension with
  logical reasoning.
\newblock \emph{arXiv preprint arXiv:2007.08124}, 2020.
\newblock URL \url{https://arxiv.org/abs/2007.08124}.

\bibitem[Lynn et~al.(2022)Lynn, Holmes, Bialek, and
  Schwab]{lynn2022decomposing}
Lynn, C.~W., Holmes, C.~M., Bialek, W., and Schwab, D.~J.
\newblock Decomposing the local arrow of time in interacting systems.
\newblock \emph{Physical review letters}, 129\penalty0 (11):\penalty0 118101,
  2022.

\bibitem[Papadopoulos et~al.(2024)Papadopoulos, Wenger, and
  Hongler]{papadopoulos2024arrows}
Papadopoulos, V., Wenger, J., and Hongler, C.
\newblock Arrows of time for large language models.
\newblock In \emph{Proceedings of the 41st International Conference on Machine
  Learning}, volume 235 of \emph{Proceedings of Machine Learning Research},
  pp.\  39509--39528. PMLR, 2024.
\newblock URL \url{https://proceedings.mlr.press/v235/papadopoulos24a.html}.

\bibitem[{Qwen Team}(2025)]{qwen2025}
{Qwen Team}.
\newblock {Qwen3} technical report.
\newblock \emph{arXiv preprint arXiv:2505.09388}, 2025.
\newblock URL \url{https://arxiv.org/abs/2505.09388}.

\bibitem[Rende et~al.(2024)Rende, Gerace, Laio, and
  Goldt]{rende2024distributional}
Rende, R., Gerace, F., Laio, A., and Goldt, S.
\newblock A distributional simplicity bias in the learning dynamics of
  transformers.
\newblock In \emph{Advances in Neural Information Processing Systems},
  volume~37, 2024.

\bibitem[Rold{\'a}n \& Parrondo(2010)Rold{\'a}n and
  Parrondo]{roldan2010estimating}
Rold{\'a}n, {\'E}. and Parrondo, J.~M.
\newblock Estimating dissipation from single stationary trajectories.
\newblock \emph{Physical review letters}, 105\penalty0 (15):\penalty0 150607,
  2010.

\bibitem[Sagawa(2026)]{sagawa2026stochastic}
Sagawa, T.
\newblock Stochastic thermodynamics for autoregressive generative models: A
  non-markovian perspective.
\newblock \emph{arXiv preprint arXiv:2604.07867}, 2026.
\newblock \doi{10.48550/arXiv.2604.07867}.
\newblock URL \url{https://arxiv.org/abs/2604.07867}.

\bibitem[Sarthi et~al.(2024)Sarthi, Abdullah, Tuli, Khanna, Goldie, and
  Manning]{sarthi2024raptor}
Sarthi, P., Abdullah, S., Tuli, A., Khanna, S., Goldie, A., and Manning, C.
\newblock Raptor: Recursive abstractive processing for tree-organized
  retrieval.
\newblock In \emph{International Conference on Learning Representations},
  volume 2024, pp.\  32628--32649, 2024.

\bibitem[Sivan et~al.(2026)Sivan, Zhong, Can, Katkov, and
  Tsodyks]{Sivan2026information}
Sivan, D., Zhong, W., Can, T., Katkov, M., and Tsodyks, M.
\newblock Information theory of random composition trees.
\newblock \emph{arXiv preprint arXiv:2610.24788}, 2026.

\bibitem[Sprague et~al.(2024)Sprague, Ye, Bostrom, Chaudhuri, and
  Durrett]{sprague2024musr}
Sprague, Z., Ye, X., Bostrom, K., Chaudhuri, S., and Durrett, G.
\newblock {MuSR}: Testing the limits of chain-of-thought with multistep soft
  reasoning.
\newblock In \emph{International Conference on Learning Representations}, 2024.
\newblock URL \url{https://arxiv.org/abs/2310.16049}.

\bibitem[Tan et~al.(2021)Tan, Watson, Chao, Li, Gingrich, Horowitz, and
  Fakhri]{tan2021scale}
Tan, T.~H., Watson, G.~A., Chao, Y.-C., Li, J., Gingrich, T.~R., Horowitz,
  J.~M., and Fakhri, N.
\newblock Scale-dependent irreversibility in living matter.
\newblock \emph{arXiv preprint arXiv:2107.05701}, 2021.

\bibitem[{Team Olmo}(2025)]{olmo2025}
{Team Olmo}.
\newblock {Olmo 3}.
\newblock \emph{arXiv preprint arXiv:2512.13961}, 2025.
\newblock \doi{10.48550/arXiv.2512.13961}.
\newblock URL \url{https://arxiv.org/abs/2512.13961}.

\bibitem[Yu et~al.(2025)Yu, Yuanchen, Du, Zhou, Qiu, Sun, Zhang, and
  Wu]{yu2025reverse}
Yu, S., Yuanchen, X., Du, C., Zhou, Y., Qiu, M., Sun, Q., Zhang, H., and Wu, J.
\newblock Reverse modeling in large language models.
\newblock In \emph{Proceedings of the 2025 Conference of the Nations of the
  Americas Chapter of the Association for Computational Linguistics: Human
  Language Technologies (Volume 2: Short Papers)}, pp.\  306--320, 2025.

\bibitem[Zhong et~al.(2023)Zhong, Cui, Guo, Liang, Lu, Wang, Saied, Chen, and
  Duan]{zhong2023agieval}
Zhong, W., Cui, R., Guo, Y., Liang, Y., Lu, S., Wang, Y., Saied, A., Chen, W.,
  and Duan, N.
\newblock {AGIEval}: A human-centric benchmark for evaluating foundation
  models.
\newblock \emph{arXiv preprint arXiv:2304.06364}, 2023.
\newblock URL \url{https://arxiv.org/abs/2304.06364}.

\bibitem[Zhong et~al.(2025)Zhong, Can, Georgiou, Shnayderman, Katkov, and
  Tsodyks]{zhong2025random}
Zhong, W., Can, T., Georgiou, A., Shnayderman, I., Katkov, M., and Tsodyks, M.
\newblock Random tree model of meaningful memory.
\newblock \emph{Physical Review Letters}, 134\penalty0 (23):\penalty0 237402,
  2025.
\newblock \doi{10.1103/g1cz-wk1l}.
\newblock URL \url{https://doi.org/10.1103/g1cz-wk1l}.

\bibitem[Zhong et~al.(2026)Zhong, Sivan, Can, Katkov, and
  Tsodyks]{zhong2026semantic}
Zhong, W., Sivan, D., Can, T., Katkov, M., and Tsodyks, M.
\newblock Semantic chunking and the entropy of natural language.
\newblock \emph{arXiv preprint arXiv:2602.13194}, 2026.
\newblock \doi{10.48550/arXiv.2602.13194}.
\newblock URL \url{https://arxiv.org/abs/2602.13194}.

\end{thebibliography}
\bibliographystyle{icml2026}

\newpage
\appendix
\onecolumn
\raggedbottom
\numberwithin{equation}{section}
\renewcommand{\thefigure}{A\arabic{figure}}
\setcounter{figure}{0}

\section{A Worked Example of Frontier Reversal}
\label{app:example}
We illustrate Eq.~\eqref{eq:reversal} with the sentence-leaf tree of one narrative text, a plot summary of the film \emph{Rocky} (661 chunker tokens, 3,205 bytes). Its 22 leaves are the sentences $s_1,\ldots,s_{22}$ (Table~\ref{tab:example}), and the chunker grouped them as
\begin{equation*}
X=\Big[\,[s_1]\;\big[s_2\,[s_3s_4]\,s_5\big]\;\big[s_6\,[s_7s_8]\,[s_9s_{10}]\,[s_{11}s_{12}]\big]\;\big[s_{13}\,s_{14}\,[s_{15}\,[s_{16}s_{17}]\,[s_{18}s_{19}]]\,[s_{20}s_{21}s_{22}]\big]\Big],
\end{equation*}
where brackets enclose chunks. The four top-level chunks follow the plot: Rocky is introduced ($s_1$); we learn his job and that the champion Apollo Creed needs an opponent ($s_2$--$s_5$); Rocky accepts the fight, trains, and meets Adrian ($s_6$--$s_{12}$); and the fight takes place ($s_{13}$--$s_{22}$). The frontiers and their reversals are
\begin{align*}
L=1:&\quad X=(s_1)(s_2\cdots s_5)(s_6\cdots s_{12})(s_{13}\cdots s_{22}),\\
&\quad R_1(X)=(s_{13}\cdots s_{22})(s_6\cdots s_{12})(s_2\cdots s_5)(s_1),\\
L=2:&\quad X=(s_1)(s_2)(s_3s_4)(s_5)(s_6)(s_7s_8)(s_9s_{10})(s_{11}s_{12})(s_{13})(s_{14})(s_{15}\cdots s_{19})(s_{20}s_{21}s_{22}),\\
&\quad R_2(X)=(s_{20}s_{21}s_{22})(s_{15}\cdots s_{19})\,s_{14}\,s_{13}\,(s_{11}s_{12})(s_9s_{10})(s_7s_8)\,s_6\,s_5\,(s_3s_4)\,s_2\,s_1,\\
L=3:&\quad X=(s_1)\cdots(s_{15})(s_{16}s_{17})(s_{18}s_{19})(s_{20})(s_{21})(s_{22}),\\
&\quad R_3(X)=s_{22}\,s_{21}\,s_{20}\,(s_{18}s_{19})(s_{16}s_{17})\,s_{15}\,s_{14}\cdots s_1,\\
L=4:&\quad X=(s_1)(s_2)\cdots(s_{22}),\qquad R_4(X)=s_{22}\,s_{21}\cdots s_1.
\end{align*}
At $L=1$ the four chunks move as units, so the perturbed text opens with the fight, told in its original order, and ends with the sentence that introduces Rocky. At $L=2$ the events within each part of the story are reversed as well, although pairs such as $s_3s_4$ (Creed's plan and his opponent's injury) keep their order. The leaf $s_1$ ends its branch at $L=1$ and is carried forward to every deeper frontier, as are $s_2$, $s_5$, $s_6$, $s_{13}$, and $s_{14}$ from $L=2$. At the deepest level, $L=4$, the frontier contains all 22 leaves, and $R_4$ reverses the sentence order completely while keeping each sentence intact. In a token-leaf tree the construction continues below the sentences, and the deepest frontier reverses the token sequence.

\begin{table}[ht]
\centering
\small
\caption{Leaves of the example tree in Appendix~\ref{app:example}, with the content of each sentence summarized.}
\label{tab:example}
\begin{tabular}{@{}llll@{}}
\toprule
Leaf & Content & Leaf & Content\\
\midrule
$s_1$ & Rocky, a struggling Philadelphia boxer, is introduced & $s_{12}$ & Adrian's brother Paulie is jealous; Rocky placates him\\
$s_2$ & He works as a debt collector for a loan shark & $s_{13}$ & The night before the match, Rocky is discouraged\\
$s_3$ & Champion Apollo Creed plans a bout in Philadelphia & $s_{14}$ & He tells Adrian he only hopes to go the distance\\
$s_4$ & Creed's scheduled opponent is injured & $s_{15}$ & The match opens with Creed's showy entrance\\
$s_5$ & Creed decides to give a local fighter a chance & $s_{16}$ & Rocky knocks Creed down in the first round\\
$s_6$ & He picks Rocky for his nickname and style & $s_{17}$ & Creed begins to take Rocky seriously\\
$s_7$ & Rocky meets the promoter & $s_{18}$ & The fight lasts all 15 rounds; both are badly hurt\\
$s_8$ & Rocky reluctantly accepts the fight & $s_{19}$ & Rocky's endurance offsets Creed's skill\\
$s_9$ & Rocky trains and accepts help from the trainer Mickey & $s_{20}$ & At the final bell the two agree to no rematch\\
$s_{10}$ & Rocky begins a relationship with Adrian & $s_{21}$ & The crowd erupts and Rocky calls for Adrian\\
$s_{11}$ & Adrian gradually comes to trust him & $s_{22}$ & Creed wins on a split decision; Rocky and Adrian embrace\\
\bottomrule
\end{tabular}
\end{table}

\section{Derivation of the Random-Tree Chunk Size}
\label{app:rtm}
\paragraph{Model.} In the random-tree model \citep{zhong2025random}, in the form with at most $K$ children per split used by \citet{zhong2026semantic}, random splits replace the chunker. A chunk of $n$ tokens splits into $K$ ordered children of sizes $(n_1,\ldots,n_K)$, with $n_k\geq0$ and $\sum_kn_k=n$, chosen uniformly among the
\begin{equation}
Z_K(n)=\binom{n+K-1}{K-1}
\end{equation}
weak compositions of $n$, that is, the placements of $K-1$ dividers among the tokens. We discard empty children. A child that receives all $n$ tokens can split again at the next level, and a single token stays as it is. Chunks split independently. Starting from a root of $N$ tokens, the frontier at level $L$ is the set of nonempty chunks after $L$ rounds of splitting, and we write $C_L(N)$ for its expected size. Since the frontier partitions the $N$ tokens, the mean chunk size is $\mu_L(N)=N/C_L(N)$.

\paragraph{One split.} A parent of $n$ tokens produces, on average,
\begin{equation}
k(s\mid n)=K\,\frac{Z_{K-1}(n-s)}{Z_K(n)},
\end{equation}
children of size $s$ ($1\leq s\leq n$), because any of the $K$ slots can hold such a child and the remaining $n-s$ tokens fill the other $K-1$ slots as a weak composition. For $n=1$ the formula gives one child of size one.

\paragraph{Binomial moments.} For $j\geq1$, the binomial moment $M_{j,L}=\sum_c\binom{|c|}{j}$, summed over the chunks $c$ of the level-$L$ frontier, counts the sets of $j$ tokens that share a frontier chunk. With the Chu--Vandermonde identity $\sum_{s=0}^{n}\binom sj\binom{n-s+K-2}{K-2}=\binom{n+K-1}{j+K-1}$, one split gives
\begin{equation}
\sum_{s=1}^{n}k(s\mid n)\binom sj
=K\frac{\binom{n+K-1}{j+K-1}}{\binom{n+K-1}{K-1}}
=q_j\binom nj,
\qquad
q_j=\frac{K}{\binom{j+K-1}{K-1}}.
\end{equation}
A set of $j$ tokens that share a chunk therefore stays together after the split with probability $q_j$, whatever the size of the parent. The root holds $\binom Nj$ such sets, so after $L$ levels $\mathbb E\,M_{j,L}=q_j^{L}\binom Nj$. For $K=4$, $q_j=24/[(j+1)(j+2)(j+3)]$.

\paragraph{Counting chunks.} Because the alternating sum of binomial coefficients vanishes, every chunk of size $s\geq1$ satisfies $1=\sum_{j=1}^{s}(-1)^{j+1}\binom sj$. Summing over the frontier chunks and taking expectations gives
\begin{equation}
C_L(N)=\sum_{j=1}^{N}(-1)^{j+1}\,\mathbb E\,M_{j,L}
=\sum_{j=1}^{N}(-1)^{j+1}\binom Nj\left[\frac{K}{\binom{j+K-1}{K-1}}\right]^L,
\end{equation}
and $\mu_L(N)=N/C_L(N)$ is Eq.~\eqref{eq:rtm}. The result passes two checks: $q_1=1$ conserves tokens, and because $q_j<1$ for $j\geq2$, $C_L(N)\to N$, one token per chunk, as $L\to\infty$. At large $N$ the alternating sum loses precision to cancellation, so we compute $C_L(N)$ by propagating the expected size distribution through $k(s\mid n)$ one level at a time. For every $N$ up to 200 that we checked, the two methods agree to machine precision.

\paragraph{Comparison with the data.}
\label{app:tree}
Let $m_L(s\mid N)$ be the expected number of frontier chunks of size $s$ for a root of $N$ tokens, so that $C_L(N)=\sum_{s\geq1}m_L(s\mid N)$. The size distribution and its mean are
\begin{equation}
p_L(s\mid N)=\frac{m_L(s\mid N)}{C_L(N)},
\qquad
\mu_L(N)=\sum_{s\geq1}s\,p_L(s\mid N)=\frac{N}{C_L(N)}.
\end{equation}
For the data, we replace expected counts by observed ones and pool over the texts $\mathcal I_L$ whose trees reach level $L$:
\begin{equation}
\mu_L^{\mathrm{tokens}}=\frac{\sum_{i\in\mathcal I_L}N_i}{\sum_{i\in\mathcal I_L}C_{i,L}},
\qquad
\mu_L^{\mathrm{bytes}}=\frac{\sum_{i\in\mathcal I_L}B_i}{\sum_{i\in\mathcal I_L}C_{i,L}}
=\mu_L^{\mathrm{tokens}}\frac{\sum_{i\in\mathcal I_L}B_i}{\sum_{i\in\mathcal I_L}N_i}.
\end{equation}
This mean runs over all chunks of the cohort, so longer texts, which contribute more chunks, carry more weight.

The theory curve in Fig.~\ref{fig:schematic}(d) is $\mu_L(974)$, converted to bytes with the corpus totals of 4,860,301 bytes for 1,115,773 tokens. At large depth it approaches one token, or about 4.36 bytes, per chunk. Each empirical point includes only the trees that reach its depth, so the deepest points need not approach exactly this limit.

\section{Construction of Semantic Trees}
\label{app:chunking}
We build semantic trees top down with a large language model, following \citet{zhong2026semantic}. The root is the full text, tokenized with the chunker's tokenizer. The model splits each span of more than one token into at most $K=4$ contiguous segments, and we recurse on every segment. Token trees continue until each leaf is a single token, whereas sentence trees stop at spans that a rule-based splitter identifies as single sentences.

The prompt depends on the span. For spans of at most six tokens, Prompt~3 asks for cut points in a numbered token list. For longer spans with at least two sentences, Prompt~2 asks for cut points between numbered sentences, so every cut falls on a sentence boundary. All other spans use Prompt~1, which returns the segments as strings. We accept a response only if it gives at least two nonempty segments whose concatenation reproduces the span, after reconciling leading whitespace and quotation marks. Otherwise we repeat the request, raising the sampling temperature from 0.1 to 0.9 in steps of 0.2; if every attempt fails, we split the span into two halves of tokens. In the corpora chunked with DeepSeek-V4-Flash-0731, this fallback handles 1.1\% of the split spans in token trees and 0.06\% in sentence trees.

We used the prompts below with DeepSeek-V4-Flash-0731, served with vLLM with reasoning disabled, for regulations, biomedical papers, arXiv papers, patent backgrounds, software manuals, product reviews, and Simple English Wikipedia. Theorem proving, narrative, Wikipedia, and dictionary were chunked with DeepSeek-V4-Flash through a hosted API (Appendix~\ref{app:data}). We added line breaks within paragraphs for display; braces mark placeholders.

\newsavebox{\promptbox}
\newcommand{\showprompt}[1]{\par\smallskip\noindent\textbf{#1}\par\nobreak\smallskip}

\showprompt{Prompt 1: Text segmentation (single-sentence spans of more than six tokens)}
\noindent System prompt:\par\nopagebreak
\begin{lrbox}{\promptbox}\begin{minipage}{0.97\textwidth}\scriptsize
\begin{verbatim}
You are a text-segmentation assistant.
Split the entire input into up to *4* contiguous, non-overlapping segments such that concatenating
them in order reproduces the original text exactly. Including ALL whitespaces and punctuation.
Each segment should be semantically coherent.
In the case of simple phrases, segment into semantically contiguous chunks of tokens.
*CRITICAL*: Preserve ALL whitespace and quotation marks exactly as it appears in the input. If the
input starts with a space, the first segment should start with that space.
Return a raw JSON array of strings — do NOT wrap in markdown or code fences.
Examples:
Input: "The quick brown fox jumps over the lazy dog."
Output: ["The quick brown fox", " jumps over", " the lazy dog."]

Input: " brown fox"
Output: [" brown", " fox"]

Input: "the lazy dog."
Output: ["the", " lazy dog", "."]

Input: " jumps over"
Output: [" jumps", " over"]
\end{verbatim}
\end{minipage}\end{lrbox}\fbox{\usebox{\promptbox}}\par\smallskip
\noindent User prompt:\par\nopagebreak
\begin{lrbox}{\promptbox}\begin{minipage}{0.97\textwidth}\scriptsize
\begin{verbatim}
```{span}```
\end{verbatim}
\end{minipage}\end{lrbox}\fbox{\usebox{\promptbox}}

\showprompt{Prompt 2: Sentence cut points (spans containing at least two sentences)}
\noindent System prompt:\par\nopagebreak
\begin{lrbox}{\promptbox}\begin{minipage}{0.97\textwidth}\scriptsize
\begin{verbatim}
You are a text-segmentation assistant **in CUT-POINT mode**.
The input will be N numbered sentences (0 … N-1).
Choose up to *3* cut points so that the resulting segments
are semantically contiguous and most conceptually disjoint from the other segments.
Return **raw JSON** – a strictly ascending list of integers in the
range 1 … N-1.  Do NOT wrap in markdown.
Example (two segments):
Input:
[0] Yeah I was in the boy scouts at the time.
[1] And we was doing the 50-yard dash racing but we was at the pier marked off and so we was doing
the 50-yard dash.
[2] There was about 8 or 9 of us you know, going down, coming back.
[3] And going down the third time I caught cramps and I started yelling 'Help!' but the fellows
didn't believe me you know.
[4] They thought I was just trying to catch up because I was going on or slowing down.
Output: [1, 3]
\end{verbatim}
\end{minipage}\end{lrbox}\fbox{\usebox{\promptbox}}\par\smallskip
\noindent User prompt:\par\nopagebreak
\begin{lrbox}{\promptbox}\begin{minipage}{0.97\textwidth}\scriptsize
\begin{verbatim}
[0] {sentence 0}
[1] {sentence 1}
...
\end{verbatim}
\end{minipage}\end{lrbox}\fbox{\usebox{\promptbox}}

\showprompt{Prompt 3: Phrase-level cut points (spans of at most six tokens)}
\noindent System prompt:\par\nopagebreak
\begin{lrbox}{\promptbox}\begin{minipage}{0.97\textwidth}\scriptsize
\begin{verbatim}
You are a phrase-level segmentation assistant.
Given a numbered token list, return a JSON array of 3 or fewer cut-points (0-based integers),
strictly increasing, each in the range 1 <= c < len(tokens). A cut-point c means a new segment
starts at token c. The result is up to 4 contiguous segments.
Each segment should be the largest contiguous group of tokens that forms a coherent phrase
(determiner + noun, adjective + noun, verb + particle). Attach sentence-final punctuation to the
preceding word.
Output ONLY the JSON array. Do not include reasoning, analysis, explanations, code fences, or prose.
Your entire response must be a single line of the form [3] or [2, 5].
Examples:
Input: ['The', ' quick', ' brown', ' fox']
Output: [3]

Input: [' jumps', ' over', ' the', ' lazy', ' dog', '.']
Output: [2]

Input: ['the', ' lazy', ' dog', '.']
Output: [1, 3]

Input: [' brown', ' fox']
Output: [1]
\end{verbatim}
\end{minipage}\end{lrbox}\fbox{\usebox{\promptbox}}\par\smallskip
\noindent User prompt:\par\nopagebreak
\begin{lrbox}{\promptbox}\begin{minipage}{0.97\textwidth}\scriptsize
\begin{verbatim}
Text span:
```{span}```

Tokens ({n} total):
0: '{token 0}'
1: '{token 1}'
...
\end{verbatim}
\end{minipage}\end{lrbox}\fbox{\usebox{\promptbox}}

\section{Estimating Irreversibility}
\label{app:observable}
Let $x_1,\ldots,x_{M(y)}$ be the scoring model's tokens for a string $y$. Its cumulative surprisal under a common prefix $h$ and its unnormalized reversal penalty are
\begin{align}
S_\theta(y\mid h)&=-\sum_{r=1}^{M(y)}\log P_\theta(x_r\mid h,x_{<r}),\\
\Sigma_\theta(y;R_L)&=S_\theta(R_Ly\mid h)-S_\theta(y\mid h),
\end{align}
and Eq.~\eqref{eq:sigma} is $\sigma_{\theta,L}(y)=\Sigma_\theta(y;R_L)/B(y)$, where $B(y)$ is the UTF-8 byte length of the forward text. To form $R_Ly$, we concatenate the token strings of the frontier chunks in reversed order and remove the leading whitespace of the new first chunk; the forward text is joined the same way. Because the trees store chunker-token spans rather than the scorer's token IDs, the scorer may tokenize a junction differently in the two strings. We score with Pythia in float32, with the prefix \lq\lq The following is a text:'' followed by two newlines and, for longer strings, a 2,048-token context with stride 512. Spectra are means of the per-text values with SEMs across texts, and SEMs of increments use the paired differences within each text. A tree that ends before level $L$ keeps its endpoint at deeper levels, so every level of a spectrum averages over the same texts. The mean-chunk-size curves, by contrast, include only the trees that reach each level.

\paragraph{Example.} Table~\ref{tab:sigma-example} applies this procedure to the tree of Appendix~\ref{app:example}, scored with the final Pythia-1.4B checkpoint (step 143,000). The forward text has $B(y)=3{,}205$ bytes and $M(y)=678$ Pythia tokens, and the model assigns it $S_\theta(y\mid h)=1{,}916.67$ nats. Moving the fight to the start of the summary ($L=1$) costs 77.40 nats, or $\sigma_{\theta,1}=77.40/3{,}205=0.0241$ nats per byte, about half of the endpoint value. Reversing the events within each part of the story ($L=2$ and 3) roughly doubles this cost. The last step only swaps the sentences within the pairs $s_{16}s_{17}$ and $s_{18}s_{19}$, and it slightly lowers the surprisal of the perturbed text, giving a negative increment. The endpoint of 0.0458 nats per byte lies below the narrative-corpus mean of 0.064.

\begin{table}[ht]
\centering
\small
\caption{Irreversibility of the example tree (Appendix~\ref{app:example}) under Pythia-1.4B at step 143,000. $S$ is the surprisal of the scored string in nats; $\Sigma=S(R_Ly)-S(y)$; $\sigma=\Sigma/B(y)$ with $B(y)=3{,}205$ bytes; $\Delta\sigma_L=\sigma_L-\sigma_{L-1}$; the last column divides $\Sigma$ by the $M(y)=678$ forward scorer tokens.}
\label{tab:sigma-example}
\begin{tabular}{@{}crrrrrr@{}}
\toprule
$L$ & Chunks & $S(R_Ly)$ (nats) & $\Sigma$ (nats) & $\sigma$ (nats/byte) & $\Delta\sigma$ (nats/byte) & $\Sigma/M$ (nats/token)\\
\midrule
0 & 1 & 1{,}916.67 & 0.00 & 0 & -- & 0\\
1 & 4 & 1{,}994.07 & 77.40 & 0.0241 & 0.0241 & 0.114\\
2 & 12 & 2{,}032.09 & 115.42 & 0.0360 & 0.0119 & 0.170\\
3 & 20 & 2{,}065.97 & 149.30 & 0.0466 & 0.0106 & 0.220\\
4 & 22 & 2{,}063.52 & 146.85 & 0.0458 & $-0.0008$ & 0.217\\
\bottomrule
\end{tabular}
\end{table}

\paragraph{Units and increments.} Each text has fixed token and byte counts, so values per forward token convert exactly to values per byte:
\begin{equation}
\frac{\Sigma}{B}=\frac{\Sigma}{M}\frac{M}{B},
\qquad
\sigma_{\mathrm{bits/byte}}=\frac{\sigma_{\mathrm{nats/byte}}}{\ln 2}.
\end{equation}
Since a leaf persists at all deeper frontiers, the increments of a tree whose deepest level is $D$ sum to its endpoint,
\begin{equation}
\sum_{L=1}^{D}\Delta\sigma_{\theta,L}(y)
=\sigma_{\theta,D}(y),\qquad \sigma_{\theta,0}(y)=0,
\end{equation}
as the $\sigma$ and $\Delta\sigma$ columns of Table~\ref{tab:sigma-example} show. The identity says nothing about whether the increments are independent or positive; the last increment in Table~\ref{tab:sigma-example} is negative.

\section{Corpus Construction and Text Lengths}
\label{app:data}

The texts come from the Stacks Project (theorem proving), NarrativeQA plot summaries (narrative), Wikipedia article openings, WordNet glosses (dictionary), consecutive sections of the U.S.\ Code of Federal Regulations, PubMed Central article bodies, arXiv preprints with inline mathematics, and USPTO patent backgrounds from the Pile, the GNU coreutils, Bash, Make, and Vim manuals, Amazon reviews, and Simple English Wikipedia openings. Each review text concatenates independent reviews in random order. We drew passages with a fixed seed and matched their lengths.

The token trees cover 100 theorem-proving, 99 narrative, 92 Wikipedia, 100 dictionary, 110 regulation, 110 biomedical, 110 arXiv, 110 patent, 95 manual, 110 review, and 110 Simple English Wikipedia texts, 1,146 in total. The sentence trees have the same counts except for narrative (100) and Wikipedia (95), 1,150 in total. These are counts of passages; several passages can come from one source document, and the software-manual passages come from only four.

\begin{figure}[t]
\centering
\includegraphics[width=\textwidth]{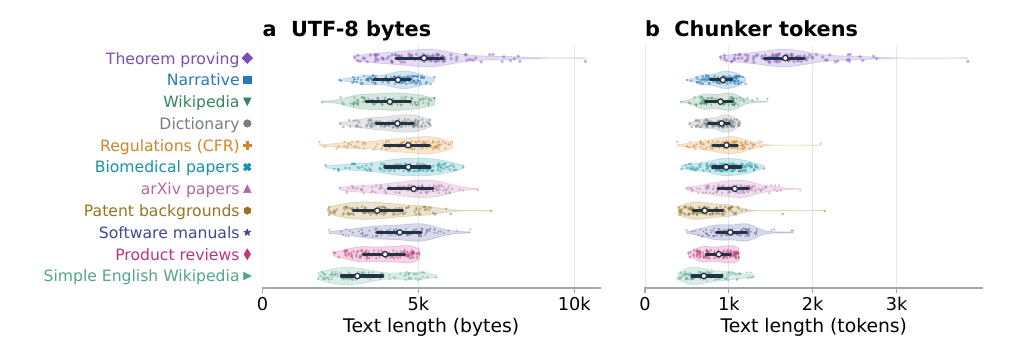}
\caption{\textbf{Text lengths.} (a) UTF-8 byte and (b) stored chunker-token lengths of the 1,146 texts (92--110 per corpus); row labels give each corpus's color and marker. Points are individual texts; violins show density estimates, black bars interquartile ranges, and white-centered circles medians.}
\label{fig:lengths}
\end{figure}

Figure~\ref{fig:lengths} shows the lengths of the 1,146 token-tree texts. Because we matched passage lengths, the byte-length distributions overlap strongly. Corpus medians range from 3,044 bytes (Simple English Wikipedia) to 5,181 bytes (theorem proving), the middle 90\% of all texts lie between about 2,500 and 5,800 bytes, and the longest passages reach 10,361 bytes. In chunker tokens, ten corpora have medians between 703 and 1,071, and theorem proving has 1,673. The tokenizer splits its mathematical notation into short pieces, about 3.1 bytes per token at the median against 4.3--5.2 for the other corpora, so theorem-proving texts are long in tokens but not in bytes. Over all texts, 1,115,773 tokens occupy 4,860,301 bytes, or 4.36 bytes per token. We use this ratio, which depends on the cohort and the tokenizer, to convert Eq.~\eqref{eq:rtm} from tokens to bytes (Appendix~\ref{app:rtm}).

We chunked theorem proving, narrative, Wikipedia, and dictionary with DeepSeek-V4-Flash through a hosted API and the other seven corpora with a locally served DeepSeek-V4-Flash-0731. To test whether the two chunkers give equivalent trees, we rechunked 48 texts of the first group with the local model and scored both tree sets. Corpus-mean spectra agreed within one SEM at every level, and the per-text correlation rose from Pearson $r=0.92$ at level one to $0.999$ at level five and beyond. The choice of chunker still changes individual segmentations.

\section{Three Forms of Sentence-Level Organization}
\label{app:increments}

\begin{figure*}[t]
\centering
\includegraphics[width=\textwidth]{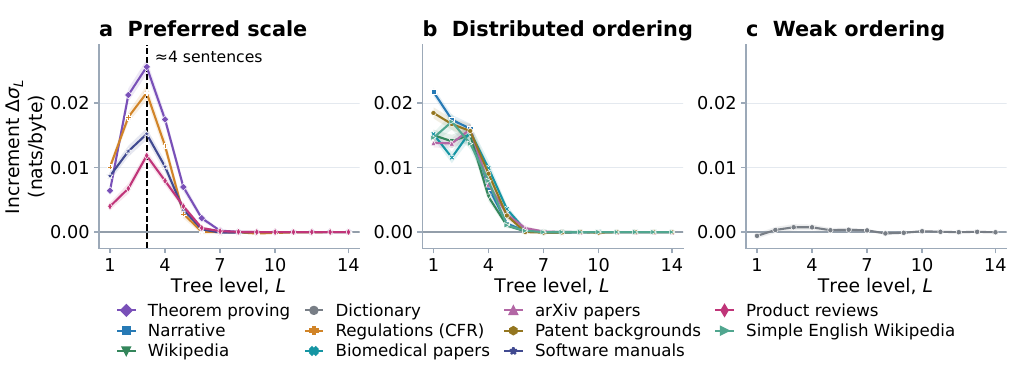}
\caption{\textbf{Paired sentence-tree increments, grouped by ordering behavior.} Mean paired increments in irreversibility between adjacent depths [Eq.~\eqref{eq:increment}], shown with $\pm 1$ SEM. (a) Corpora with a preferred coherence scale; the reference line marks a median parent chunk size of approximately four sentences. (b) Corpora with ordering distributed across scales. (c) Corpora with weak sentence-order sensitivity. The panels share the same vertical scale, and the legend applies to all panels.}
\label{fig:increments}
\end{figure*}

To see at which scales sentence order matters in each corpus, we compute for each text the change in irreversibility between adjacent frontier depths,
\begin{equation}
    \Delta\sigma_{\theta,L}(y)
    =\sigma_{\theta,L}(y)-\sigma_{\theta,L-1}(y).
    \label{eq:increment}
\end{equation}
The increments of a text sum to its endpoint in Fig.~\ref{fig:spectra}(b), and their means fall into three patterns.

\paragraph{Weak sentence-order sensitivity.}
In the dictionary corpus the increments stay small at every depth [Fig.~\ref{fig:increments}(c)]. Each definition is self-contained, so reversing the order of intact entries costs little, and the corpus is nearly reversible under frontier reversal.

\paragraph{Ordering distributed across scales.}
Narratives, Wikipedia and Simple English Wikipedia articles, biomedical and arXiv papers, and patent backgrounds have sizable increments at several depths [Fig.~\ref{fig:increments}(b)]. Narratives already pay a large penalty at the coarsest reversal and keep accumulating irreversibility as the frontier reaches smaller chunks, as expected if order matters both between neighboring sentences and across the arc of a story or explanation. The increments of a text vanish once its frontier consists only of sentence leaves.

\paragraph{A preferred coherence scale.}
In theorem proving, regulations, software manuals, and reviews, the mean increment peaks at $L=3$ [Fig.~\ref{fig:increments}(a)], where the parent chunks being split contain about four sentences (corpus medians 3.5--4.0). Increments are smaller at coarser and finer depths, so the cumulative penalty grows fastest at this scale. A short lemma or proof step, a function description, or a compact regulatory clause would be a unit of about this size.

The four-sentence line in Fig.~\ref{fig:increments}(a) refers to the internal nodes at level $L-1$ whose children are reversed for the first time at level $L$. We count the sentence leaves of these parents, take the median within each tree, and then the median across trees. At $L=3$ this gives 4.0 for theorem proving and manuals and 3.5 for regulations and reviews. The child chunks formed at this level are smaller, typically about two sentences.

\section{Spectra and Acquisition Times of All Corpora}
\label{app:allcorpora}
\begin{figure}[t]
\centering
\includegraphics[width=\textwidth]{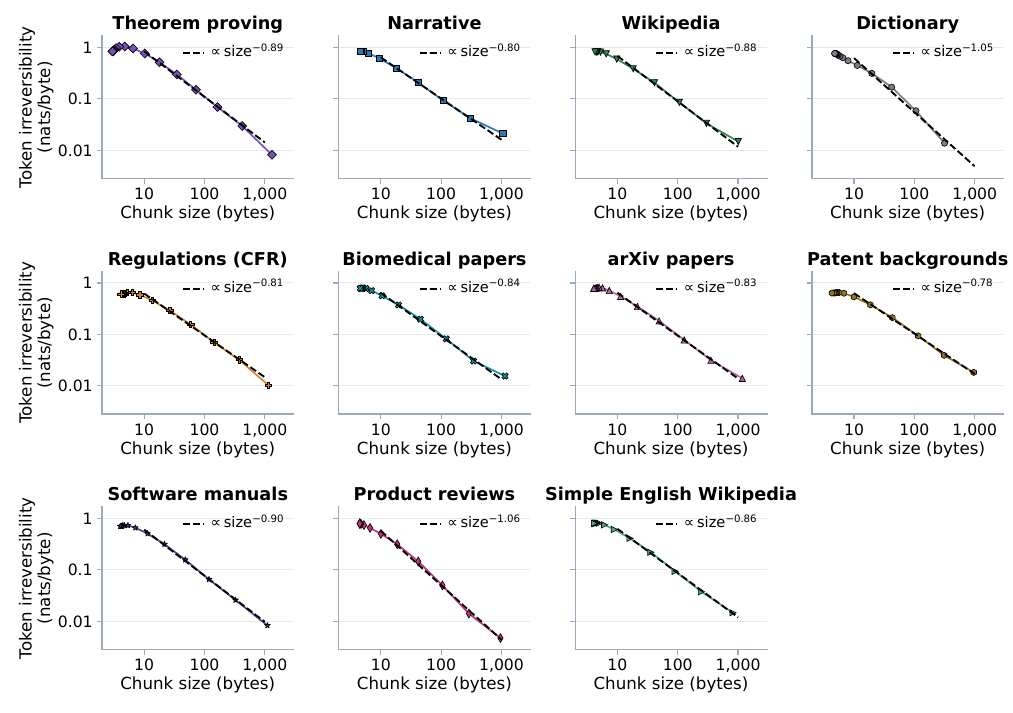}
\caption{\textbf{Token-tree irreversibility against chunk size for all corpora.} Mean irreversibility at the final Pythia-1.4B checkpoint ($\pm1$ SEM) against the pooled mean chunk size of each tree level retained by the acquisition gates (Appendix~\ref{app:spread}), on logarithmic axes. Dashed lines are least-squares power-laws over 10--1,000 bytes, with the fitted exponent in each legend. The narrative panel repeats Fig.~\ref{fig:abstract}(a).}
\label{fig:spectra-all}
\end{figure}

\begin{figure}[t]
\centering
\includegraphics[width=\textwidth]{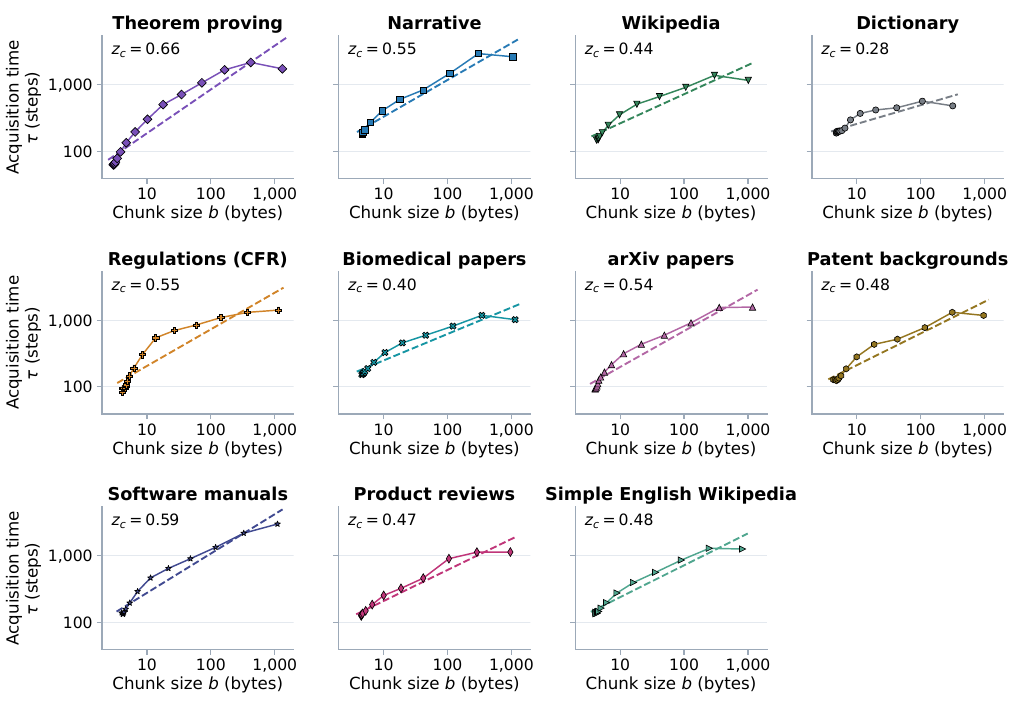}
\caption{\textbf{Acquisition time against chunk size for all corpora.} Acquisition time $\tau$, the training step at which a level first reaches half of its final irreversibility, against the pooled mean chunk size $b$; one point per level. Dashed lines are the least-squares fits $\tau=a_cb^{z_c}$ of Section~\ref{sec:pretraining}, with $z_c$ given in each panel. Panels for dictionary, Wikipedia, arXiv papers, and theorem proving repeat Fig.~\ref{fig:learning}(e--h).}
\label{fig:tau-all}
\end{figure}

Figure~\ref{fig:spectra-all} plots the token-tree irreversibility of every corpus against pooled mean chunk size, as Fig.~\ref{fig:abstract}(a) does for narrative. Between 10 and 1,000 bytes, least-squares power-laws give exponents between $-0.78$ and $-0.90$ for nine corpora, and the dictionary and product reviews fall more steeply ($-1.05$ and $-1.06$). Below about 10 bytes, where chunks approach single tokens, the curves flatten, and theorem proving peaks near 5 bytes. Figure~\ref{fig:tau-all} plots acquisition time against the same chunk size with the fitted law of Eq.~\eqref{eq:powerlaw}, as Fig.~\ref{fig:learning}(e--h) does for four corpora; its exponents are those of Fig.~\ref{fig:rescaling}(d).

\section{An Alternative Collapse by First-Rise Progress}
\label{app:collapse}
\begin{figure*}[t]
\centering
\includegraphics[width=\textwidth]{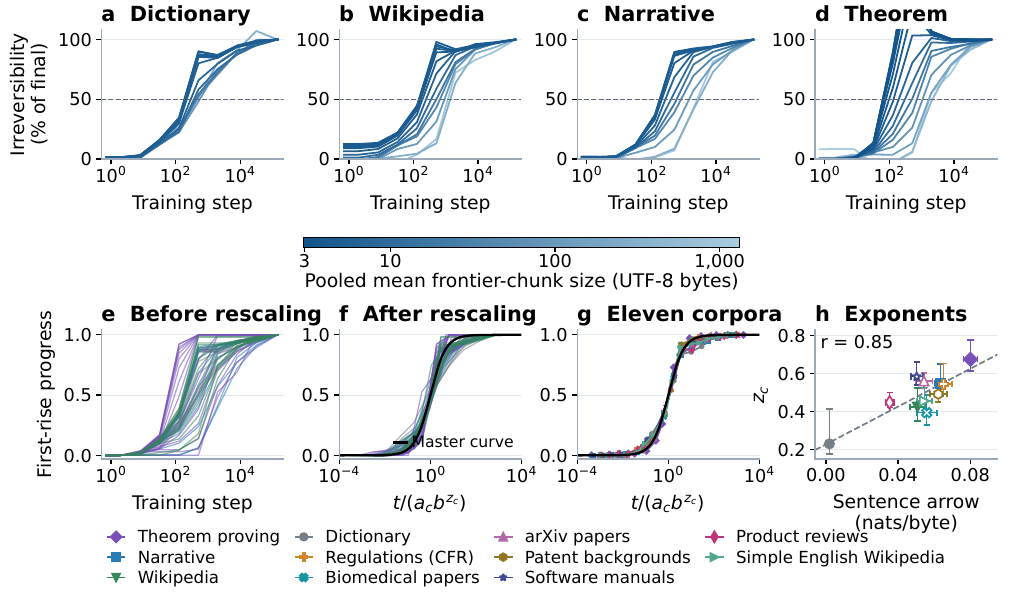}
\caption{\textbf{Alternative collapse by first-rise progress, complementing Fig.~\ref{fig:rescaling}.} (a--d) Final-value-normalized acquisition at ten Pythia checkpoints, as in Fig.~\ref{fig:learning}(a--d) but with narrative in place of arXiv papers; the shared logarithmic colorbar encodes pooled mean chunk bytes. The dashed line marks 50\%; theorem proving's peak exceeds the displayed range. (e,f) The corpora of (a--d) before and after rescaling, using byte-normalized first-rise progress and the size-weighted chunk size. (g) The same fit for all eleven corpora, binned only for display. Black curves in (f,g) are the fitted logistic function. (h) Corpus-specific exponent versus sentence irreversibility; horizontal and vertical 95\% intervals bootstrap texts and level trajectories, respectively. The dashed line is an unweighted regression.}
\label{fig:collapse}
\end{figure*}

The collapse of Section~\ref{sec:pretraining} (Fig.~\ref{fig:rescaling}) normalizes each acquisition curve by its final value, fits the power-law of Eq.~\eqref{eq:powerlaw} to the 50\% crossing times, and then rescales time with these fits unchanged. Here we present an alternative collapse that complements it and checks that its conclusions do not depend on these choices. The alternative differs in three ways. It measures progress as the first rise of byte-normalized irreversibility above its initial value, which removes nonzero starting values and later declines; it weights chunk sizes by their length; and it fits the exponents and a shared logistic shape jointly to all checkpoint observations rather than to crossing times (Fig.~\ref{fig:collapse}). Despite these differences, the exponents agree with those of Section~\ref{sec:pretraining} to within 0.06 and rank the corpora almost identically (Spearman $\rho=0.96$).

\subsection{Acquisition Curves}
\label{app:collapse-fine}
Figure~\ref{fig:collapse}(a--d) shows the final-value-normalized acquisition curves of Section~\ref{sec:pretraining} for dictionary, Wikipedia, narrative, and theorem proving, one curve per tree level; darker blue marks smaller pooled mean chunk sizes. As in Fig.~\ref{fig:learning}(a--d), curves for small chunks generally rise before those for large chunks, and the separation between levels grows from dictionary to theorem proving. Measured with first-rise progress, the latest half-acquisition time in the dictionary is only 2.9 times the earliest (Appendix~\ref{app:spread}). Dictionary text has almost no order above the sentence (Section~\ref{sec:spectra}), so even its coarse-level curves mostly register local disruption where reversed chunks meet, and there is little to delay. The same ratio is 8.3 for Wikipedia, 17.2 for narrative, and 36.9 for theorem proving, the order of their sentence-level irreversibility (0.002, 0.051, 0.064, and 0.080 nats per byte, respectively). Texts with more large-scale order thus take longer to acquire it (Appendix~\ref{app:collapse-sentence}).

Acquisition is not always monotone. In theorem proving, the finest levels, with chunks of about 3--5 bytes or roughly single tokens, overshoot: their irreversibility peaks at step 512 at up to 187\% of its final value and then declines, whereas levels with chunks of 10 bytes or more reach their maximum only at the final checkpoint. The final model shows the same pattern across levels, with theorem proving's token-tree irreversibility peaking near 5-byte chunks ($L=9$) and decreasing for smaller ones [Fig.~\ref{fig:spectra}(a) and inset]. The early model may penalize any reordering of mathematical symbols and later learn that many expressions stay plausible when their parts are exchanged, as in symmetric relations or commutative operations, but our measurements do not establish this mechanism.

\subsection{Fitted Collapse}
To measure how much later larger chunks are learned, and whether the delay differs between corpora, we summarize each curve by its half-acquisition time $t_{1/2}$, the training step at which a level has gained half of its eventual increase in irreversibility, and ask how $t_{1/2}$ depends on chunk size.

Let $s_{c,L}(t)$ be the median per-text irreversibility, in nats per byte, of corpus $c$ at level $L$. We subtract its initial value and divide by the total change,
\begin{equation}
q_{c,L}(t)=
\frac{s_{c,L}(t)-s_{c,L}(0)}
{s_{c,L}(T)-s_{c,L}(0)},\quad T=143000.
\label{eq:progress-q}
\end{equation}
Because some curves overshoot and then decline (Appendix~\ref{app:collapse-fine}), we clip $q_{c,L}$ to $[0,1]$ and take its running maximum, which gives the first-rise progress $p_{c,L}(t)$ (Appendix~\ref{app:collapse-estimators}); $t_{1/2}$ is the step at which $p_{c,L}$ first reaches $1/2$. Unlike the per-token curves in Fig.~\ref{fig:collapse}(a--d), $p_{c,L}$ uses byte-normalized values.

We fit the scaling form
\begin{equation}
\begin{split}
p_{c,L}(t)&\simeq F\!\left(\log_{10}
\frac{t}{a_c b_{c,L}^{z_c}}\right),\\
F(u)&=\left[1+\exp(-\kappa u)\right]^{-1}.
\end{split}
\label{eq:collapse}
\end{equation}
Here $a_c$ sets the time scale of corpus $c$, $z_c$ measures the delay with chunk size, and $\kappa$ is a steepness shared by all corpora. Unlike the pooled mean of Section~\ref{sec:pretraining}, the chunk size here weights each chunk by its length in bytes: with $\ell_{i,j,L}$ the byte length of chunk $j$ in text $i$,
\begin{equation}
b_{c,L}=\med_{i\in(c,L)}
\left[\frac{\sum_j\ell_{i,j,L}^{\,2}}{\sum_j\ell_{i,j,L}}\right].
\end{equation}
The bracket is the expected size of the chunk that contains a byte chosen uniformly at random, so large chunks dominate it.

The fitted half-acquisition time is then
\begin{equation}
t_{1/2}(c,b)=a_cb^{z_c},
\qquad
\frac{t_{1/2}(c,2b)}{t_{1/2}(c,b)}=2^{z_c}.
\label{eq:halftime}
\end{equation}
A larger exponent means a stronger delay of coarse relative to fine scales; it does not by itself mean slower learning, which also depends on $a_c$. Dictionary, Wikipedia, narrative, and theorem proving have exponents of 0.230, 0.424, 0.550, and 0.676, so doubling the chunk size multiplies their half-acquisition times by about 1.17, 1.34, 1.46, and 1.60.

Before rescaling, the curves of the four corpora spread over a wide range of training steps [Fig.~\ref{fig:collapse}(e)]; after dividing time by $a_cb^{z_c}$, they approach a common sigmoid [Fig.~\ref{fig:collapse}(f)]. The same fit covers all eleven corpora [Fig.~\ref{fig:collapse}(g)], using all 1,395 positive-checkpoint observations from 155 level curves and no interpolated crossings, with a steepness of about 2.98. In cross-validation over curves, corpus-specific exponents give an RMSE of 0.0562, compared with 0.0624 for a single shared exponent of about 0.504, so the collapse is approximate and the corpora differ reproducibly.

\subsection{Relation to Sentence-Order Sensitivity}
\label{app:collapse-sentence}
The exponent $z_c$ increases with deepest sentence-tree irreversibility [Fig.~\ref{fig:collapse}(h); Pearson $r=0.85$]. So does the logarithm of the spread of empirical half-acquisition times $\tau$ across levels ($r=0.80$; Appendix~\ref{app:spread}). Both associations rest mainly on the two ends of the range, dictionary and theorem proving. Among the corpora between 0.05 and 0.065 nats per byte, the exponents vary widely without following the sentence penalty, so the regressions describe these eleven corpora rather than a general law.

\subsection{Estimators of the Fitted Collapse}
\label{app:collapse-estimators}
The collapse uses the byte-normalized median $s_{c,L}(t)=\med_i[\Sigma_{\theta(t)}(y_i;R_L)/B_i]$. With $q_{c,L}$ from Eq.~\eqref{eq:progress-q}, the first-rise progress at checkpoint $t_j$ is
\begin{equation}
p_{c,L}(t_j)=\max_{k\leq j}
\left\{\min\left[1,\max\left(0,q_{c,L}(t_k)\right)\right]\right\},
\end{equation}
which follows the initial rise and ignores any later decline. We fit all eleven corpora jointly to the 1,395 positive-checkpoint observations of 155 level curves, using the size-weighted chunk size of Appendix~\ref{app:collapse}. The common steepness is $\kappa=2.979$, the in-sample RMSE is 0.0532, and the cross-validated RMSEs are 0.0562 with corpus-specific exponents and 0.0624 with a shared exponent. Panel (g) of Fig.~\ref{fig:collapse} averages the observations within common 0.4-decade bins of rescaled time and places each mean at the geometric-mean time of its bin. Panels (a--d) use the estimator $A_{c,L}$ of Appendix~\ref{app:spread}.

\section{Half-Acquisition Times and Uncertainty}
\label{app:spread}
\label{app:estimators}
We use the deduplicated Pythia-1.4B model at the checkpoints $t=0,2,8,32,128,512,2000,8000,32000,143000$, with about 2.10 million training tokens per optimizer step. Logarithmic axes show initialization at $t=0.7$.

The acquisition curves of Figs.~\ref{fig:learning}, \ref{fig:rescaling}, and \ref{fig:collapse}(a--d) use
\begin{equation}
m_{c,L}(t)=\med_{i\in(c,L)}\frac{\Sigma_{\theta(t)}(y_i;R_L)}{M_i},
\qquad
A_{c,L}(t)=\frac{m_{c,L}(t)}{m_{c,L}(T)},
\end{equation}
where $M_i$ counts the forward scorer tokens of text $i$ and the median runs over the texts whose trees reach level $L$. These curves may overshoot; we neither subtract the initial value nor force them to increase. We keep a level only if it contains at least ten texts and its final value $m_{c,L}(T)$ passes two thresholds. It must exceed 0.02 nats per token. It must also exceed three times the signal at initialization, defined as the absolute value at $t=0$ of the median over texts of the difference between the mean per-token surprisals of the reversed and forward strings, each averaged over its own tokens. Level one of the dictionary falls below the 0.02 floor. The four corpora of Fig.~\ref{fig:collapse}(a--d) keep 58 level curves (580 checkpoint observations), and all eleven corpora keep 155.

In Section~\ref{sec:pretraining} the chunk size is the pooled mean
\begin{equation}
b_{c,L}=\frac{\sum_{i\in(c,L)}B_i}{\sum_{i\in(c,L)}C_{i,L}},
\end{equation}
where $B_i$ is the UTF-8 byte length of text $i$, $C_{i,L}$ is the number of chunks on its level-$L$ frontier, and the sums run over the texts of corpus $c$ whose trees reach level $L$. The same quantity appears in Figs.~\ref{fig:abstract}(a), \ref{fig:schematic}(d), and \ref{fig:spectra}(a, inset). Sizes enter in bytes, and the unit is absorbed into $a_c$. For each corpus we fit Eq.~\eqref{eq:powerlaw} by ordinary least squares of $\log_{10}\tau$ on $\log_{10}b$, with $\tau$ the interpolated 50\% crossing defined below, and Fig.~\ref{fig:rescaling} rescales time with these fits unchanged. The fits use the acquisition times of 155 levels; the reference logistic in Fig.~\ref{fig:rescaling}(b,c) is fitted to the 1,395 positive-checkpoint observations of the same levels. Error bars on the exponents in Figs.~\ref{fig:learning} and \ref{fig:rescaling} are $\pm1.96$ standard errors of the slope, treating levels as independent.

\begin{figure}[t]
\centering
\includegraphics[width=\textwidth]{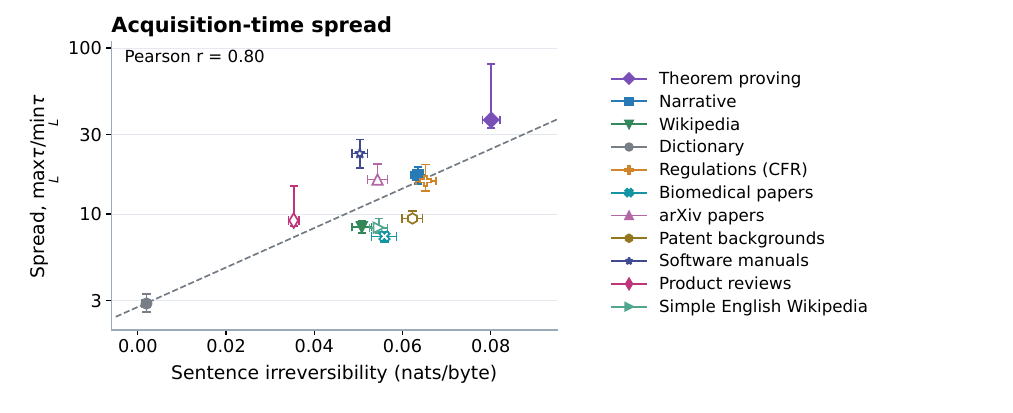}
\caption{\textbf{Acquisition-time spread across eleven corpora.} First-rise spread $W_c$, on a logarithmic axis, against deepest sentence-tree irreversibility. Bars show 16--84\% bootstrap intervals over texts, and the dashed line is an unweighted least-squares fit of $\log_{10}W_c$. Filled markers identify theorem proving, narrative, Wikipedia, and dictionary.}
\label{fig:spread}
\end{figure}

In Section~\ref{sec:pretraining} and Fig.~\ref{fig:collapse}(a--d), $\tau$ is the first crossing of $A=1/2$; for the spread $W_c$ defined below (Fig.~\ref{fig:spread}) it is the first crossing of $p=1/2$, the first-rise progress of Appendix~\ref{app:collapse}. For either variable $v$, if two positive checkpoints satisfy $v_j<1/2\leq v_{j+1}$, we interpolate in log time,
\begin{equation}
\log_{10}\tau=\log_{10}t_j+
\frac{1/2-v_j}{v_{j+1}-v_j}
\left(\log_{10}t_{j+1}-\log_{10}t_j\right).
\end{equation}
This empirical crossing differs from the fitted half-time of Eq.~\eqref{eq:halftime}. The first-rise spread of a corpus is
\begin{equation}
W_c=\frac{\max_L\tau(c,L)}{\min_L\tau(c,L)}.
\end{equation}
It is about 2.9 for dictionary, 8.3 for Wikipedia, 17.2 for narrative, and 36.9 for theorem proving. For the intervals in Fig.~\ref{fig:spread}, we resample texts 1,000 times and recompute the level medians, crossings, and spreads. The intervals of theorem proving and reviews are asymmetric because a small shift of a median can move a crossing to the next, distant checkpoint.

For the exponents of the alternative collapse (Appendix~\ref{app:collapse}) and for the first-rise spread, unweighted least-squares regressions across the eleven corpora give
\begin{align}
z_c&\simeq0.227+4.98\,\sigma_c^{\mathrm{sent}},
& r&=0.85,\\
\log_{10}W_c&\simeq0.440+11.89\,\sigma_c^{\mathrm{sent}},
& r&=0.80.
\end{align}
Here sentence irreversibility is in nats per byte. These are not the exponents of Section~\ref{sec:pretraining}; those, fitted to the crossings of $A=1/2$ with the pooled mean chunk size, give $r=0.81$ ($p=0.002$; Fig.~\ref{fig:rescaling}d). In Fig.~\ref{fig:collapse}(h), horizontal 95\% intervals come from resampling texts and vertical ones from resampling whole level curves; the vertical intervals can be asymmetric when a resample omits the coarsest level.

Rank correlations are weaker: Spearman $\rho=0.50$ ($p=0.12$) for the exponents of the alternative collapse and, for the spread, $\rho=0.48$ ($p=0.13$) with interpolated crossings and $\rho=0.54$ ($p=0.09$) on the checkpoint grid. Much of the trend comes from the two ends of the corpus range.

\section{Larger-Model Replication}
\label{app:olmo}
We repeat the pre-training analysis with \texttt{allenai/Olmo-3-1125-32B}, keeping the texts, trees, reversals, gates, and estimators of the Pythia analysis. We use its stage-one checkpoints (initialization and steps 1,000, 2,000, 5,000, 8,000, 16,000, 32,000, 64,000, 128,000, 256,000, 512,000, and 656,000) and treat step 656,000, the end of stage one, as the final checkpoint.

\begin{figure*}[t]
\centering
\includegraphics[width=\textwidth]{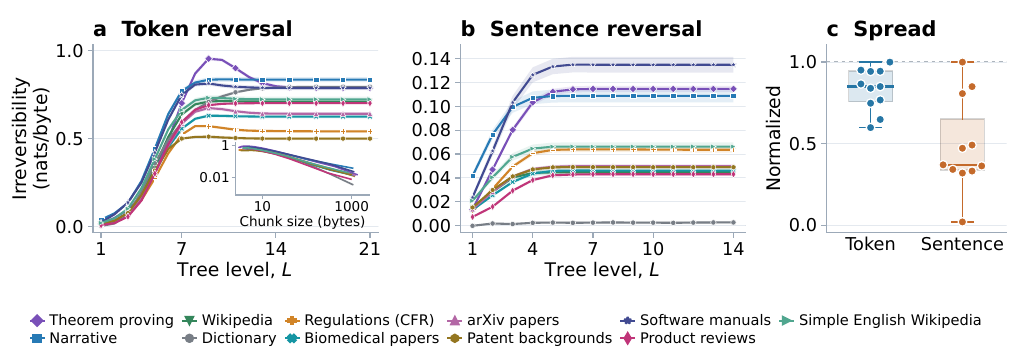}
\caption{\textbf{Irreversibility spectra under OLMo-3-32B.} The layout of Fig.~\ref{fig:spectra} for the final stage-one checkpoint (step 656,000), with the same texts and trees. (a) Mean cumulative irreversibility under reversal of trees with token leaves; inset: the same spectra against the pooled mean chunk size, on logarithmic axes. (b) The same for trees with sentence leaves. Shading indicates $\pm1$ SEM. (c) Corpus means at the deepest frontier, normalized separately for each reversal type by the largest corpus mean.}
\label{fig:olmo-spectra}
\end{figure*}

\paragraph{Spectra.} Figure~\ref{fig:olmo-spectra} repeats Fig.~\ref{fig:spectra} for the final stage-one checkpoint. The token-tree spectra have the same shape as under Pythia, including the decline with chunk size (inset) and the peak of theorem proving near 5-byte chunks; their endpoints lie between 0.50 and 0.83 nats per byte, compared with 0.61--0.84 for Pythia. The sentence-tree spectra again vary much more across corpora [Fig.~\ref{fig:olmo-spectra}(c)], and the dictionary again stays near zero (0.003 nats per byte). The leaders change: software manuals (0.135), theorem proving (0.115), and narrative (0.109) come first, and the other corpora lie between 0.043 and 0.066.

\begin{figure*}[t]
\centering
\includegraphics[width=\textwidth]{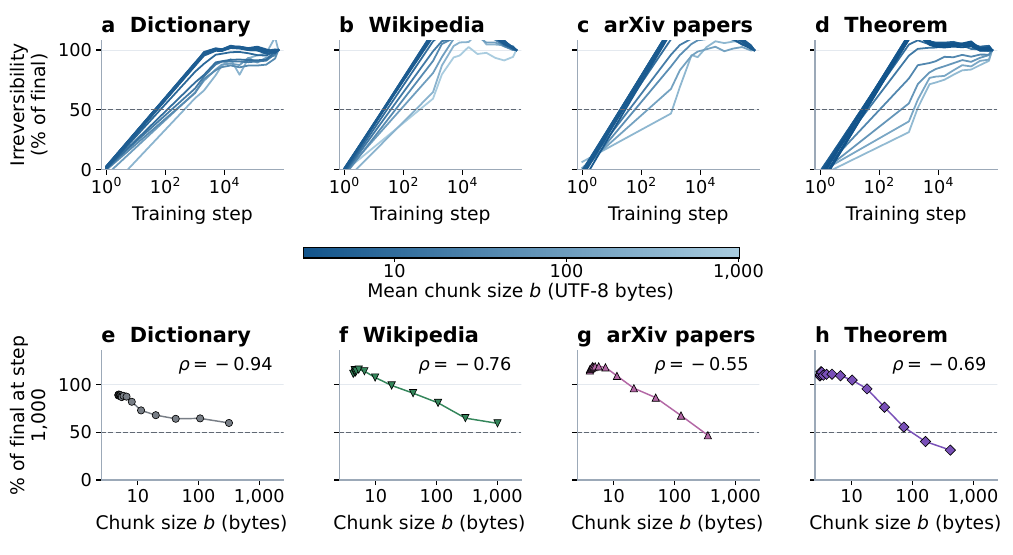}
\caption{\textbf{Acquisition under OLMo-3-32B.} (a--d) Irreversibility as a percentage of its final stage-one value for dictionary, Wikipedia, arXiv papers, and theorem proving, one curve per tree level, shaded by the pooled mean chunk size $b$, as in Fig.~\ref{fig:learning}(a--d). Initialization is drawn at $t=1$; no checkpoint lies between it and step 1,000 (8.39 billion tokens), so the first segment of each curve is not resolved. (e--h) The percentage reached at step 1,000 against $b$ for the same corpora, one point per level; $\rho$ is the Spearman correlation. The dashed lines mark 50\%.}
\label{fig:olmo-acquisition}
\end{figure*}

\paragraph{Why acquisition is qualitatively different.} OLMo trains on 8,388,608 tokens per step, four times as many as Pythia, and has no checkpoint between initialization and step 1,000, which comes after 8.39 billion training tokens. All 155 Pythia acquisition times lie between steps 63 and 2,984, before 6.3 billion tokens. If OLMo learns on a similar token scale, nearly the entire rise of every curve falls in this unobserved interval. Indeed, the curves in Fig.~\ref{fig:olmo-acquisition}(a--d) jump from zero at initialization (drawn at $t=1$) to most of their final value at step 1,000, and the straight segment between the two points does not trace the rise. Of the 152 level curves that pass the gates, 140 already exceed half of their final value at step 1,000. Their acquisition times are censored, so the power-laws of Fig.~\ref{fig:learning}(e--h) cannot be estimated.

\paragraph{What can be tested.} The progress each level has reached at step 1,000 needs no crossing. It decreases with chunk size in every corpus [Fig.~\ref{fig:olmo-acquisition}(e--h)], with Spearman correlations between $-0.55$ and $-0.99$ ($p<0.05$ in all eleven): as for Pythia, fine scales are closer to their final values than coarse ones at the first checkpoint. The grid cannot resolve how strongly acquisition is delayed. Exponents fitted to whole trajectories are poorly constrained and show no reliable association with sentence irreversibility (Spearman $\rho=0.27$, $p=0.42$), and corpus-specific exponents predict held-out curves no better than a shared exponent. OLMo thus replicates the spectra and the fine-before-coarse ordering but can neither confirm nor reject the learning-time correlations found with Pythia; a test needs checkpoints within the first few billion training tokens.

\clearpage
\section{Post-Training Protocol and Scope}
\label{app:posttraining}
We use the final OLMo-3-32B base model (\texttt{Olmo-3-1125-32B}) and the released checkpoints that end each post-training stage: \texttt{Olmo-3-32B-Think-SFT}, \texttt{Olmo-3-32B-Think-DPO}, and \texttt{Olmo-3-32B-Think} after RLVR. The trajectory in Fig.~\ref{fig:posttraining}(c) adds intermediate checkpoints of the same chain, 94 in total, from early pre-training to the end of RLVR.

For post-training we measure sentence-level irreversibility without semantic trees, which corresponds to the deepest frontier of a sentence tree: we split each text into sentences with a fixed regular expression, reverse their order, and join them with an empty separator. This can leave one junction without a space, but the strings are identical at every checkpoint. We score in float32 with the plain-text prefix used elsewhere in this paper and no chat template. Means and SEMs are over texts, and differences between stages compare the same texts.

Qwen3-32B (revision \texttt{9216db57}) writes the explanations with thinking enabled, temperature 0.6, top-$p$ 0.95, top-$k$ 20, and seed zero. An explanation that reaches the correct answer can still contain invalid steps. The MuSR questions we keep are substantially easier for OLMo than those we discard. Several questions can share one story or passage, and our text-level SEMs and binomial intervals do not account for this dependence.

We measure accuracy with greedy decoding in vLLM at bf16 precision. The SFT, DPO, and RLVR checkpoints use the same chat template, whereas the base model receives a plain-text reasoning prompt, so the step from base to SFT changes both the model and the prompt. LogiQA has 649 English test questions after we removed two with malformed options, and LSAT pools the logical reasoning, reading comprehension, and analytical reasoning sections of AGIEval. Of these, we keep the 501 LogiQA and 900 LSAT questions whose explanations reach the correct answer.

We also scored the context and the explanation of each text separately. On LogiQA, SFT changes their irreversibility by $-0.0003$ and $-0.0017$ nats per byte, compared with $+0.0044$ for the full text; on LSAT the three changes are $+0.0025$, $-0.0019$, and $+0.0015$. On MuSR the explanation alone changes by $+0.0010$ and the full text by $+0.0076$; the story alone changes by $+0.0015$, measured on all stories rather than on the kept subset. Each value is normalized by its own text length, so the parts do not add up to the whole.

For ZebraLogic-MC, the irreversibility texts cover 537 of 650 questions from a sample of puzzles. The base model's generation limit truncates 334 of its 650 completions, so the accuracy gain at SFT depends on this limit. Sentence irreversibility decreases at SFT, so post-training does not raise it on every kind of text.

\end{document}